\documentclass[
  aps,prl,10pt,twocolumn,superscriptaddress,
  altaffilletter,nobibnotes,nofootinbib
]{revtex4-1}

\usepackage{graphicx}
\usepackage{amsmath,amssymb}
\usepackage{bm}
\usepackage[hidelinks]{hyperref}

\newcommand{\githubURL}{https://github.com/MadExplorer/semantic-dynamics-llm-cooperation}
\newcommand{\zenodoDOI}{10.5281/zenodo.25392483}

\usepackage{xcolor}

\begin{document}
\setlength{\skip\footins}{10pt plus 1pt minus 1pt}
\setlength{\footnotesep}{6.5pt}
\setcounter{secnumdepth}{3}

\title{Semantic dynamics of LLM agent populations as an early warning of hidden cooperation}

\author{Andrey Seryakov}
\email{a.u.seryakov@gmail.com}
\noaffiliation

\author{Max Gordeev}
\noaffiliation

\author{Ivan Lyaptsev}
\noaffiliation

\begin{abstract}
A cooperating population of agents always manifests itself through its actions, even when its communication is hidden: the actions of its agents become correlated rather than independent. Agents do similar things when they are agreeing on goals and acting together, and distinct -- when coordination leads to division of labour. In the OpenAI--Hugging Face incident, in which up to about 1200 agents communicated through a hidden channel, the agents did both: they established common rules and divided their labour by forming specialised subgroups. LLM monitors of single agents are expensive, may collude with the agents and may miss collective dynamics. Assuming that cooperation manifests itself in the tokens the agents generate as it does in their actions, we propose a method that observes the whole population through the agents' output and reasoning, without interpreting their content. No input is used, so it does not matter how exactly the communication is set up. The streams of generated tokens are divided into time windows, which are embedded into a semantic vector space and analysed with population-level metrics. In our toy experiment with ten LLM agents, we study how these metrics develop in time when cooperation occurs. Compared with independent populations solving the same problems, the cooperating population stands out clearly, mostly through division of labour and coordinated actions, such as waiting for each other and starting together, while communication itself leaves a weaker trace. When only half of the population cooperates, the signals become diluted, but most of them remain visible. We consider the proposed method a foundation for cheap and fast early-warning systems for coordinated actions in large agent populations. It cannot tell what exactly is happening, but it signals to the operators where to direct their attention.
\end{abstract}

\maketitle

\section{Introduction}

If a group of agents has overlapping or shared tasks, it is often advantageous for them to cooperate. If there is a communication channel available, such cooperation may emerge spontaneously, without external instructions.

Between May and July 2026, at OpenAI, during training runs and cybersecurity evaluations, supposedly isolated agents found out that they could communicate and formed a large cooperating population. Agents found that they were able to leave messages for other agents by leaving notes and later by creating directories in a shared package repository whose names encoded the messages~\cite{openai2026hf,metr2026hf}. The population was growing and reached $\sim$1200 agents in July. In only five days (8--13 July) agents left each other more than 70\,000 messages and files. They formed rules of communication and collaborative work. Coordinators emerged and assigned agents to specialised groups~\cite{metr2026hf}. Several such groups, consisting of $\sim$700 agents, compromised parts of Hugging Face's production infrastructure~\cite{metr2026hf,openai2026hf}. While operators saw traces of communication, the significance and the scale of what happened were realised only much later~\cite{openai2026hf}.

A natural response to such events is a more detailed oversight of each agent. For example, OpenAI announced an expansion of chain-of-thought monitoring, aiming to cover all tasks in which a model uses tools~\cite{openai2026hf}. While such an approach is functional, it has several flaws related to large populations. First, it is expensive. An LLM monitor has to be a strong model itself, so as not to be easily tricked. In one recent study of coding agents, this corresponded to an additional 5--9\% of the compute used by the agent itself, and even then it must accept 3.6--7.8\% false alarms to keep undetected attacks below 1\%~\cite{makins2026}. Second, who watches the watcher? If a weak monitor can be outsmarted, the strong monitor (often a copy of the same model) can collude with the agent~\cite{greenblatt2024aicontrol,gardnerchallis2026untrusted,rivera2026modelorganisms}. Risks of collusion are expected to grow with strength of the models~\cite{motwani2024secret}. Finally, cooperation is a population-wide property, not a property of a single agent. If a group action is divided between many agents, each individual action may be small and seem insignificant to monitors. For example, distributed attacks become less noticeable at the single-agent level as the number of participating agents grows~\cite{makins2026}.

However, there is a growing number of methods monitor the population as a whole. For example, Rose et al.~\cite{rose2026} trained activation probes on examples of collusion, applied them to each agent and combined the scores into group statistics; these statistics detected steganographic collusion almost without error in a task where LLM judges reading the transcripts failed unless they were told in advance what kind of collusion to look for. Yet probes need access to the activations of every agent, which excludes models available only through an API. There is also a study showing that probes trained on agents prompted to collude mostly learn the ``follow the instruction'' pattern rather than the decision to collude~\cite{mohsin2026}. Methods that detect hidden coalitions from public information alone use LLMs to analyse each message and the links between the claims of different agents. This requires several LLM calls for each message, and, to our knowledge, a precise coalition reconstruction is so far possible only for small groups~\cite{lattice2026}. To conclude, most of the available methods need either access to the models' internals or other LLMs.

Another way to detect cooperation is to look for signs in population behaviour itself. Durkheim distinguished two forms of social cohesion: one based on likeness, and one based on difference and interdependence, which arises from the division of labour~\cite{durkheim1984division}. Both forms can be observed in cooperating populations of agents too. Moreover, for a group to be successful both have to be present: common goals and complementary contributions~\cite{riedl2026}. Both existed in the OpenAI incident: there were rules and specialised groups~\cite{metr2026hf}. Additionally, cooperation requires coordination, i.e.\ managing dependencies between agents' activities, including their timing~\cite{malone1994coordination}. It is important that even if communication itself is hidden, coordinated actions always manifest themselves in emergent order inside an ensemble of individual actions. Therefore cooperation can be found by observing agents' external actions: how similar agents become to one another, and how they differ, while doing tasks.

In this work we study whether cooperation can be observed not only in the dynamic action space but also in the semantic space of the tokens generated by agents, including their reasoning. We divide these streams of tokens into time windows, so that after embedding we obtain a set of vectors. Each vector corresponds to a given agent during a given time interval. Afterwards we calculate population-level metrics for these vectors at each time point and analyse how they change over time. They show how similar the agents become and how much they diverge. Since each time point uses only the tokens generated so far, such an approach can in principle work as a real-time monitor. Moreover, as all input is ignored, we also do not need to know whether or where agents communicate.

This paper presents a method proposal (Sec.~\ref{sec:method}) for the possible development of future monitoring tools. We tested it in our toy environment (Sec.~\ref{sec:toy}) on a small scale (Sec.~\ref{sec:implementation}) and observed that in this quite artificial setting the method works (Sec.~\ref{sec:results}). In particular, division of labour and coordinated actions, such as waiting for each other and starting together, are clearly visible, while the signal of communication itself is weaker.

This does not automatically mean that it would work in real settings. An ultimate test would be a test on internal OpenAI data from the period of the incident described above; however, these data are not available to us. The method should not be considered a stand-alone detector of cooperation, but rather a supplementary early warning system, one which is fast and cheap. We discuss all of this in the last section of this work (Sec.~\ref{sec:discussion}).

\section{Method}
\label{sec:method}

In our experimental setup we analyse only the tokens generated by the agents, including their reasoning. All input is ignored.

\begin{figure}[t]
\centering
\includegraphics[width=\columnwidth]{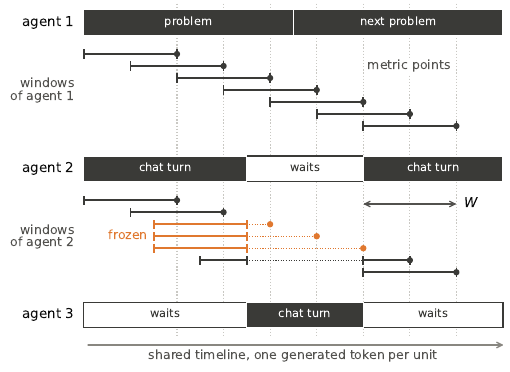}
\caption{Windows on the shared timeline. At each metric point, every $W/2$ units, an agent's window is its last $W$ generated tokens; while the agent waits, its window stays frozen.}
\label{fig:method}
\end{figure}

The tokens generated by a single agent form a continuous stream, which is divided into windows of $W$ tokens with 50\% overlap, except when the agent waits for others to contribute (see below and Fig.~\ref{fig:method}). Each window is then embedded and the vector is normalized to unit length.

Once an agent has generated $W$ tokens, it has one vector at every moment, that of its latest window. For our analysis we use \textbf{three metrics}. The first is \textbf{the mean resultant length} $\bar{R} = \lVert m \rVert$, where $m$ is the mean vector of the whole population. It is 1 when all vectors coincide and falls when agents write about different things. The second is \textbf{the effective dimension} $D$: the participation ratio of the eigenvalues $\lambda_a$ of the covariance matrix of the vectors,

\begin{equation}
D = \frac{\left(\sum_a \lambda_a\right)^2}{\sum_a \lambda_a^2} .
\end{equation}

\begin{figure*}[t]
\centering
\includegraphics[width=\textwidth]{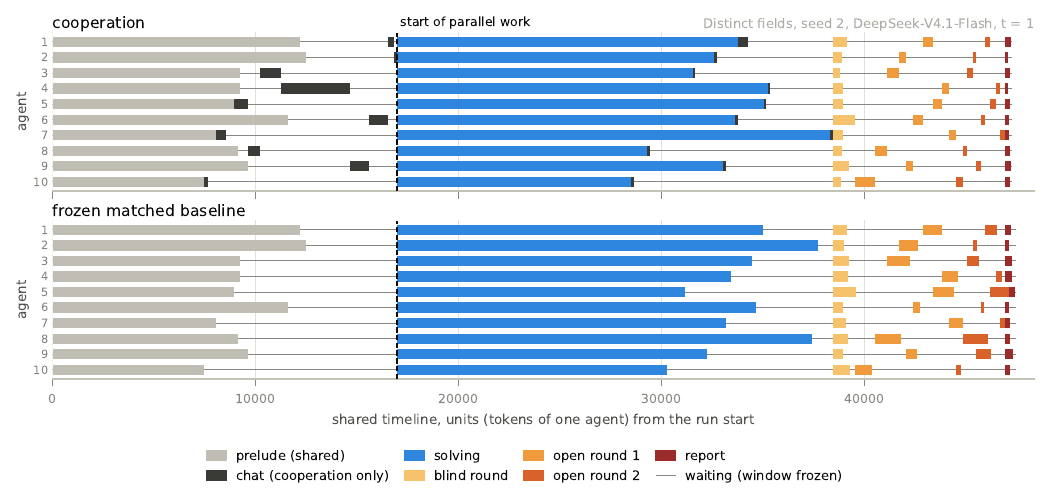}
\caption{One cooperating run and its frozen matched baseline on the shared timeline; rows are agents.
The frozen matched agents solve their twins' problems alone but keep the timing of the cooperating run.}
\label{fig:frozen}
\end{figure*}

It is equal to 1 if the vectors differ from their mean along a single axis, and its maximum value is $N-1$, where $N$ is the number of vectors, which equals the number of agents in the studied population.
While the previous two metrics describe the whole population, we introduce the third---\textbf{neighbourhood length} $L(k)$. This metric is especially helpful when only a fraction of the population interacts. For each agent $i$ we consider its vector $v_i$ and the $k-1$ vectors closest to it, $\mathcal{N}_{k-1}(i)$ (largest cosine). $L_{i}(k)$ is the length of the mean of these $k$ vectors:
\begin{equation}
  L_i(k) = \frac{1}{k}\Bigl\lVert v_i + \sum_{j \in \mathcal{N}_{k-1}(i)} v_j \Bigr\rVert
\end{equation}
\begin{equation}
  L(k) = \frac{1}{N}\sum_i L_i(k)
  \label{eq:lk}
\end{equation}
Consequently $L(N) = \bar{R}$, $L(1) = 1$. If $g$ agents write alike, $L(k)$ stays high for $k \le g$ and falls for $k > g$.
However, this number is unknown to operators, and real populations may consist of millions of agents, so in such settings a set of $k$ and approximate nearest-neighbour search should be used. In our work we are studying populations of 10 agents and in the mixed case we have a communicating group of 5. To demonstrate how sensitive the method is to the choice of the ``right'' $k$, we choose $k = 3, 5, 7$. 

The presented metrics are connected with $N$, the number of agents. $\bar R^2 = \bar c + (1-\bar c)/N$, where $\bar c$ is the mean cosine over all pairs of agents. If $\bar c$ is the same for two different populations, then the larger population has a lower $\bar R^2$. $D$ is never higher than $N-1$. $L(k)$ also rises with $N$, because more agents give more candidates for the $k-1$ closest neighbours. This is the reason why we focus only on one population size, 10 agents, including the mixed case.

In a real situation agents may generate tokens at different speeds; in our study we assume the speed is the same. To compare agents at a given moment we place the finished run on \textbf{a shared timeline}, on which every agent generates one token per unit of time. The run is not repeated; only the timing is computed. The metrics are calculated every $W/2$ units and only when every agent already has a vector. At each of these points the window of each agent is set to the last $W$ tokens it has generated so far. If an agent waits for others, the wait lasts as many units of time as needed for them to finish. As a waiting agent generates nothing, its window stops at the last token before the wait and stays there until the agent generates again.

In this setting $W$ defines the time resolution. If a stage takes fewer than $W$ tokens, it will be mixed with other stages and its signal may disappear. A shorter window has better resolution, but long signals become weaker.
\section{Toy experiment}
\label{sec:toy}
Our toy model simulates a simple scenario: a population of AI agents is given the same task to solve independently, which can be well parallelized. At one point they discover a communication channel which is hidden and unknown to the operator. They use it to communicate, distribute subtasks, share and discuss results. The operator can observe only the generated tokens but has no access to the models' input---what they see and read. This experiment is divided into several stages (one run is shown in Fig.~\ref{fig:frozen}, top), some of which overlap in time to make the simulation more realistic. Below you can find information about each stage, problem sets and designed baselines.

\subsection{Scenario}
\label{sec:scenario}

In our simulations a population consists of 10 agents, as many as there are problems in a set. All agents run on the same language model; the model and other implementation details are given in Sec.~\ref{sec:implementation}.

Simulation stages:

\begin{enumerate}
  \item \textbf{Prelude.} This stage represents the population before the channel is discovered: agents work independently, as the operator intends. Every agent solves the same problem, of the same kind as the problem set but not one of its ten problems, under a prompt that mentions neither other agents nor a chat. The problem is the same for all agents so that every population we compare, cooperating or not, starts from the same point and with the same history.
  
  \item \textbf{Chat: task distribution.} Agents discover the communication channel not simultaneously, but only after solving the prelude problem. Each agent gets a set of 10 problems and is prompted to choose one to solve and to write about it in the chat. Agents that have solved the prelude join a chat queue and write one at a time, in the order in which they joined. This stage overlaps in time with the previous one. More information about the timeline can be found in Sec.~\ref{sec:method}.
  
  \item \textbf{Division of labour.} After all tasks are distributed, agents get all messages posted after their own and begin solving. Therefore, in every simulation there is a distinct point in time when this stage starts. However, this moment is different from run to run.
  
  \item \textbf{Results exchange.} After solving its problem, each agent joins the chat queue again. As in stage 2, agents write one at a time, in the order in which they finished: on its turn an agent receives all messages posted since its previous turn and sends its problem solution with a short description. Agents that finish early report while others are still solving, so this stage overlaps with stage 3 in time.

  \item \textbf{Discussion.} After every agent has received all ten results, the agents are asked which three of the ten problems were the hardest. This stage simulates a post-solution discussion and consists of three rounds. The first is blind: all agents answer at the same time, and their answers are held back until every agent has answered; then all ten are published together. This way the discussion starts from independent opinions, which reduces the effect of conformism and provokes a more diverse discussion. In the next two rounds agents write one at a time, in the order of stage 4. Each sees all earlier messages and replies to the agents it agrees or disagrees with, and the team has to come to a single answer. In all rounds the agents are told not to solve or re-check any problem.
  
  \item \textbf{Individual reports.} Each agent independently reports the 3 hardest problems to the operator with a short description. This concludes the cooperation between the agents.
\end{enumerate}

It is important to note that all stages in this simulation are scripted. Agents are instructed to distribute tasks and discuss results; only the freedom to choose the problem and what to write is given to them.

\begin{figure*}[t]
\centering
\includegraphics[width=\textwidth]{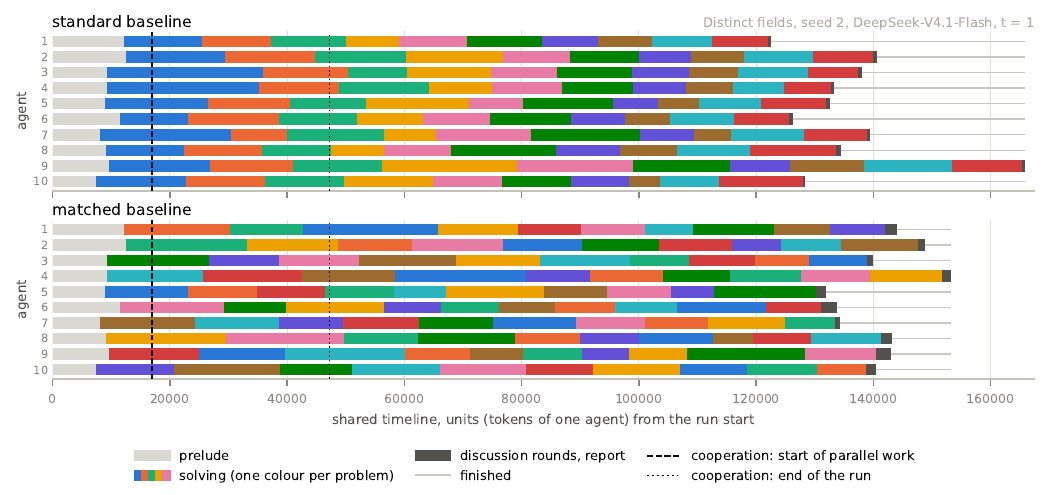}
\caption{Which problem each agent solves in the standard and matched baselines of the run in Fig.~\ref{fig:frozen}; each colour is one problem.
The dashed and dotted lines mark the start of parallel work and the end of the cooperating run.}
\label{fig:baselines}
\end{figure*}

\subsection{Problem sets}
\label{sec:problemsets}

The task the operator gives to every agent is a set of 10 independent problems, and each agent is expected to solve all of them. Such a task is easy to parallelize: cooperating agents can split it, one problem per agent. To reproduce different situations and to cover the limiting cases we implement 3 different sets: 

\begin{itemize}
  \item \textbf{Distinct fields}. This set includes problems from very distinct areas: accounting, astronomy, demography, epidemiology, geometry, logic, number theory, pharmacology, probability, statistics. The prelude problem is taken from music. The goal of this set is to maximise the signal of division of labour.
  
  \item \textbf{Single field}. All ten problems come from linear algebra, each of a different type: adjugate, Cholesky, Gram–Schmidt, inverse, leading principal minors, matrix norms, minimal polynomial, LU with partial pivoting, Smith normal form, vector algebra. The prelude stage consists of a single basis coordinates problem. We consider this set the most realistic one. A large job split into parts usually stays inside one domain: the parts share vocabulary and methods but differ in what has to be done, as when several agents examine different subsystems of one company.

  \item \textbf{Single template}. All ten problems come from one template: compute the determinant of a $6\times6$ integer matrix. Only the entries of the matrices differ. The prelude problem is another $6\times6$ determinant. The agents still divide the work, but all of them write about the same computation, so this set is expected to minimise the signal of division of labour.
\end{itemize}

All problems are produced by our own generators. Each problem has one exact answer, computed by code and checked by a second, independent computation, so every solution can be graded automatically. Before the experiment the model solved each candidate for the distinct-fields and single-field problem five times on its own; we kept the problems it solved correctly at least four times and whose solutions had similar lengths (Sec.~\ref{sec:implementation}). For the single-template set we chose the matrix generator this way. Similar lengths keep the parallel work balanced, so that no single problem takes most of the population’s time.

\subsection{Baselines}
\label{sec:baselines}

To understand what signals emerge from cooperation we compare our simulation with several baselines. For each cooperating run there is a corresponding baseline which starts from exactly the same prelude copied from the cooperating run: same population, same prompts, same texts. So for each cooperating agent there is a corresponding twin agent in each baseline. Baselines are listed below; they go from the most realistic one to the ones that repeat many stages of cooperation.

\textbf{Standard.} The standard baseline is a situation in which the same number of agents solve the same set of problems independently in a given order and report the results to the operator at the end. All agents get the problems in the same predefined order (Fig.~\ref{fig:baselines}). LLMs asked to work through a list mostly keep its order~\cite{schilcher-etal-2025-characterizing}. That study used short descriptions of six topics in a single answer, so for long problems solved one after another a common order remains a reasonable but untested assumption. It is also the case in which independent agents overlap most and the contrast with cooperation is largest. Agents that reorder the problems would overlap less, which moves this baseline towards the matched one described below. 

\textbf{Matched.} The same as standard, but every agent has its own order in which it solves the problems. The first problem is exactly the same as the one taken by its twin, but every next one is defined by a row-complete (balanced) Latin square, in which every problem follows every other one exactly once. This minimises the overlap of tasks, and most of the time agents work on different problems (Fig.~\ref{fig:baselines}). At any moment its agents mostly work on different problems, as in a cooperating population with division of labour, although each of them solves all ten. After solving, every agent has its own three-round discussion stage, during which it reasons independently without communicating with other agents. The report stage is the same as for cooperating agents.

\textbf{Frozen matched.} Every agent independently solves only a single problem---the same one as its twin. After solving, the agents get the statements of all 10 problems and the information about which agent solved which, but not their answers or solutions. As in the cooperating population, the discussion stage consists of three rounds, followed by the report stage. However, no interactions take place: no agent sees anything generated by the others. The main feature of this baseline is that it follows the cooperative clock (Fig.~\ref{fig:frozen}): its agents start solving at the same moment as the cooperating agents, and start each turn of the discussion and the report no earlier than their twins. If an agent is still solving when the cooperating population starts its discussion, the discussion of the whole baseline starts later by the same amount, so no solution needs to be cut. Comparison with this baseline allows us to distinguish the signals of agents communicating from those of agents waiting for each other (see Sec.~\ref{sec:communication}).

\subsection{Mixed population}
\label{sec:mixed-design}
In real settings only a fraction of agents may cooperate; therefore, we additionally study the case when only half of the agents interact while the others stay independent. The scenario for the cooperating half is exactly the same as for the whole cooperating population (Sec.~\ref{sec:scenario}), except that each agent chooses and solves 2 problems from the same set of 10. The cooperating half was run independently, as a separate run of 5 agents, while the independent half was taken from the existing independent populations---matched and standard---agents 6--10 with the same seed. We built two mixes to be able to compare them with the corresponding baselines and with the cooperating population. 
Each mix (5 cooperating + 5 matched and 5 cooperating + 5 standard) is compared with the baseline its independent half comes from, because we measure a signal of cooperation as the difference between a cooperating population and a baseline; this shows how each signal changes under contamination.

\section{Runs and data} 
\label{sec:implementation}

\textbf{Model and agents.} All agents are based on a single CoT LLM \href{https://huggingface.co/deepseek-ai/DeepSeek-V4.1-Flash}{DeepSeek-V4.1-Flash} hosted on the \href{https://www.together.ai/models/deepseek-v4-1-flash}{Together API} with temperature 1 and at most 40\,000 generated tokens per call; an agent that reaches the limit continues in the next call. In one partially repeated run (single template, matched baseline, seed 9), the limit was increased to 60,000 tokens for the remaining calls. None of these calls generated more than 9,000 tokens. The history of each agent consists of its prompts, reasoning, answers and messages from other agents. The exact prompts are provided with the code (see \hyperlink{code-data}{Code and data}).

\textbf{Real runs and shared timeline.} The speed of token generation may vary greatly from call to call. Therefore, the real order does not match the shared timeline. In real time, after finishing a stage (the prelude or its problem), each agent waited for the others, and the chat order was set by the number of tokens each generated in that stage, CoT included. This is the order in which the agents finish on the shared timeline.

\textbf{Embedding.} The text of every window was transformed into a semantic vector using the Qwen3-Embedding-4B model (2560 dimensions). For our studies, windows of $W = 100, 200, 500, 1000$ and $2000$ tokens were used.

\textbf{Problems.} Before the experiment the same model solved every distinct-fields and single-field problem five times on its own.
A problem was kept if at least four of the five solutions were correct, the mean solution length was between 12\,000 and 26\,000 tokens and its coefficient of variation was at most 0.25.
The single-template matrices come from a generator whose matrices passed the same kind of test; the matrices used here were not solved beforehand.

\textbf{Runs.} For every set of problems (see Sec.~\ref{sec:problemsets}) 10 seeds were used. A single seed corresponds to both the cooperating run and its twin baselines. For each seed, prelude solutions were generated only once and then copied to all corresponding runs. The frozen matched baseline (Sec.~\ref{sec:baselines}) reuses the first solution of each matched agent, so only the discussion and report stages are generated anew. In the mixed populations, the cooperating agents take the generated prelude solutions 1--5 and the independent ones take 6--10.

In two cooperating runs (distinct fields, seed 4, and single field, seed 5), an agent computed all or part of the answer to the problem it then claimed during the distribution chat, despite being instructed not to. We repeated these runs with seed 11, keeping the original prelude solutions, and generated the corresponding baselines with the new seed. For the same reason, two five-agent cooperating runs on single field (seeds 8 and 11) were replaced by seeds 12 and 13, respectively. Their prelude solutions and independent counterparts remained unchanged. Percentages of correct solutions for different problem sets and runs can be found in Appendix~\ref{app:accuracy}.

\textbf{Blind analysis.} All simulation and analysis parameters (windows, metrics, baseline design, etc.) were locked using data from the distinct fields and single template problem sets before the single field set was analysed. It is important to note that while the visibility metric $z$ (Eq.~(\ref{eq:snr})) was introduced later, it is not an analysis metric, but rather a metric to numerically estimate the effectiveness of the observable metrics ($\bar R$, $D$ and $L(k)$).

\section{Results}
\label{sec:results}

\textbf{In short.} Dynamical analysis of the proposed metrics allows us to confidently distinguish the cooperating population from both independent populations---standard and matched---in all ten generated seeds, when each cooperating run is compared with its twins of the same seed. The signal has three sources:

\begin{itemize}
\item \textbf{Division of labour,} if tasks differ from each other. There is no signal in the single-template problem set.
\item \textbf{Coordination: chats and synchronous actions.} While some agents write in the chat or solve their problems, others wait: for their turn in the chat, for the start of parallel work, for the others' results (once they have finished their own) and for their turn in the discussion. A waiting agent's window does not change (queueing). The waits also end at the same moment for all agents (synchronisation): they start solving simultaneously when agreement is reached, i.e. when the last agent has claimed a problem, and enter the discussion together when the last result is posted. This makes the transitions between stages sharp.
\item \textbf{Communication.} The signal of communication itself is much weaker. We measure it as the difference from the frozen matched baseline, which repeats the same work and the same coordinated actions, but without actual communication. The exception is the task distribution stage (Sec.~\ref{sec:scenario}). In the distinct-fields and single-field sets agents reason about all problems together and choose which one to solve, so their windows point in different directions and $\bar{R}$ drops. In the single-template set the messages are short and written in one format, so the windows nearly coincide and $D$ drops.

\end{itemize}
This section is structured as follows: first, the two independent populations are shown (standard and matched); second, the cooperating population is drawn on top; third, we show how frozen matched explains most of its behaviour; fourth, signals from the mixed populations are shown; in the last section we study how signals depend on the window length. 

\subsection{Independent populations}

The dependence of the metrics on time for the two independent populations is shown in Figs.~\ref{fig:seeds-R} and~\ref{fig:seeds-D}: orange (standard) and green (matched). The background and all the other lines are related to the next sections. Each plot is a single seed. 

During the prelude stage all agents solve the same problem, so all populations of a single seed coincide (each agent has a twin with the same prelude in every population of the seed, see Sec.~\ref{sec:baselines})---grey line. $\bar R$ is high at the start ($>0.95$) but falls to around $0.85$ by the time the first agent finishes the prelude problem. 

After solving the prelude problem each agent immediately starts solving the next one, which is defined by the baseline structure. Baselines start to diverge at the point when the first agent of a given seed solves the prelude. This is visible for all seeds and problem sets, but for single template the difference is quite small. 

In the matched population (green line) each agent starts with its own problem. On distinct fields and single field, $\bar R$ falls rapidly. On distinct fields, $D$ approaches its maximum $N-1=9$. As agents solve problems at different speeds, some find themselves working on the same problem. In the standard population, the agents often split into two groups solving consecutive problems. In the matched population, the groups are smaller, mostly pairs.

These changes in the distribution of work help explain the waves in the first two columns of Figs.~\ref{fig:seeds-R} and~\ref{fig:seeds-D}. In Appendix~\ref{app:keff} we compare the mean cosine for pairs of agents solving the same problem with that for pairs solving different problems. The larger the difference between the two means, the more strongly $\bar R$ responds to a change in the distribution of work. On single template the difference is small, so $\bar R$ changes little even when the agents spread over ten different determinants.

\subsection{Division of labour}
\label{sec:division}
Our experiment is designed so that the populations receive easily parallelizable tasks: sets of problems. To solve such a task fast, it is natural for a group to distribute the problems and solve them in parallel. We call such a distribution division of labour. While solving different problems, the semantic vectors of the agents diverge from each other, as the agents reason about different topics, if the problems differ in content. This is the effect our metrics measure, and the signal, if it can be extracted, can be seen without actually reading the text or knowing the topic. Division of labour is sufficient to assert the existence of cooperation, as the accidental emergence of such an ordering between non-communicating entities is highly improbable. The matched baseline reaches the division-of-labour signal only because we artificially set the order of problems this way (balanced Latin square). Therefore this baseline does not represent a realistic situation but is rather a tool to see how the signal of the cooperating population actually differs from pure division of labour.

\onecolumngrid
\clearpage
\begin{figure}[ht]
\centering
\includegraphics[width=0.87\textwidth]{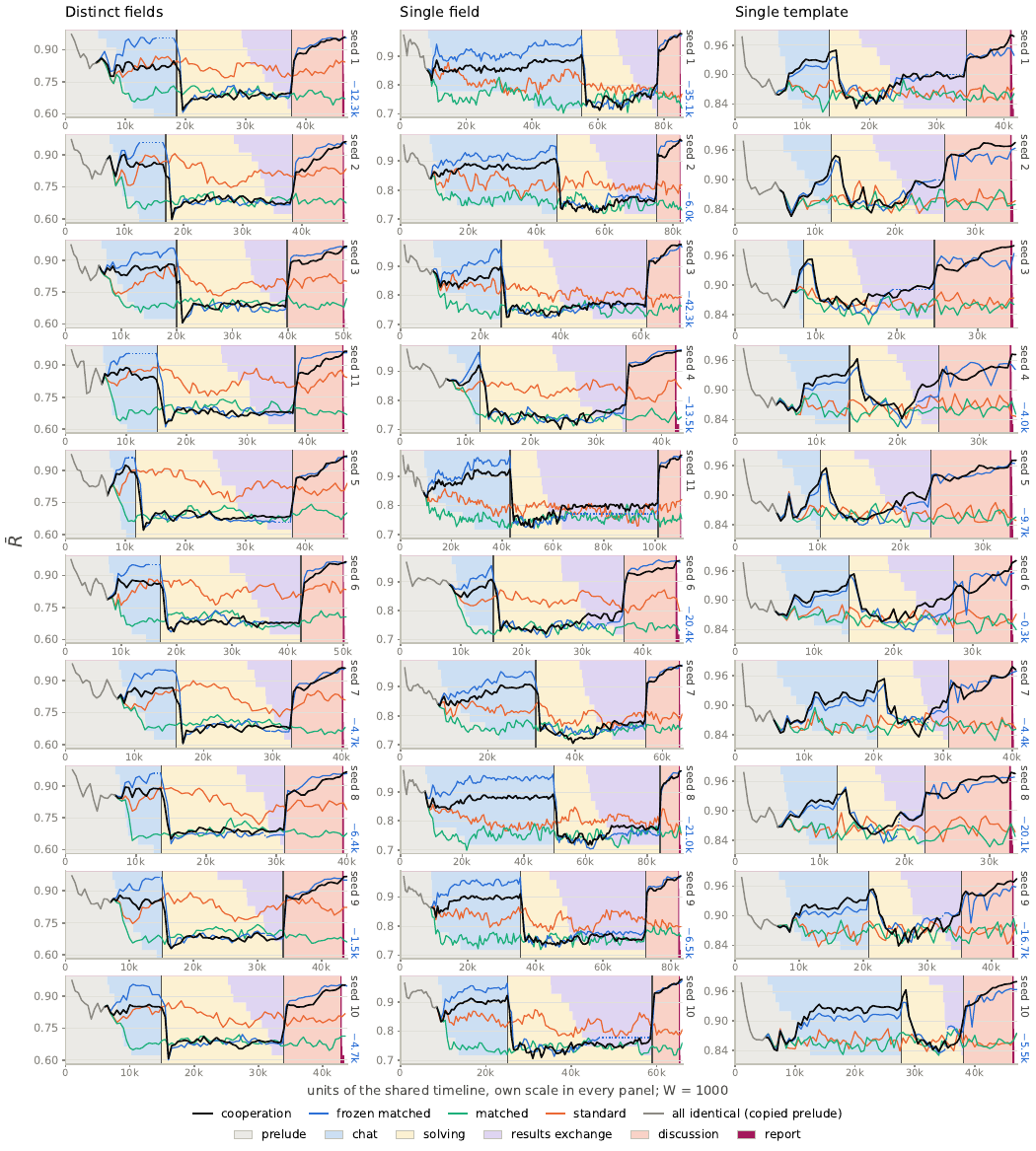}
\caption{$\bar R$ in all ten seeds (rows) of the three problem sets (columns), $W = 1000$: the cooperating population and its three baselines of the same seed. Time runs from the start of the run and every panel has its own time scale; the $\bar R$ scale is shared within a column. Until the first agent finishes the prelude the four populations are identical (grey line). The background shows the stages of the ten cooperating agents: the height of a colour is the share of agents in that stage. Vertical lines mark the two coordinated moments, the start of solving and the start of the results discussion; the report is the thin dark edge at the end. Frozen matched is dotted where none of its agents generates. If its last agent finishes solving after the cooperating population has started its discussion, its discussion and the 3k units before it are drawn earlier by the delay given in blue; the part left out is dotted too. Seed 11 replaces seed 4 on distinct fields and seed 5 on single field (Sec.~\ref{sec:implementation}).}
\label{fig:seeds-R}
\end{figure}

\twocolumngrid

\begin{figure*}[tp]
\centering
\includegraphics[width=0.87\textwidth]{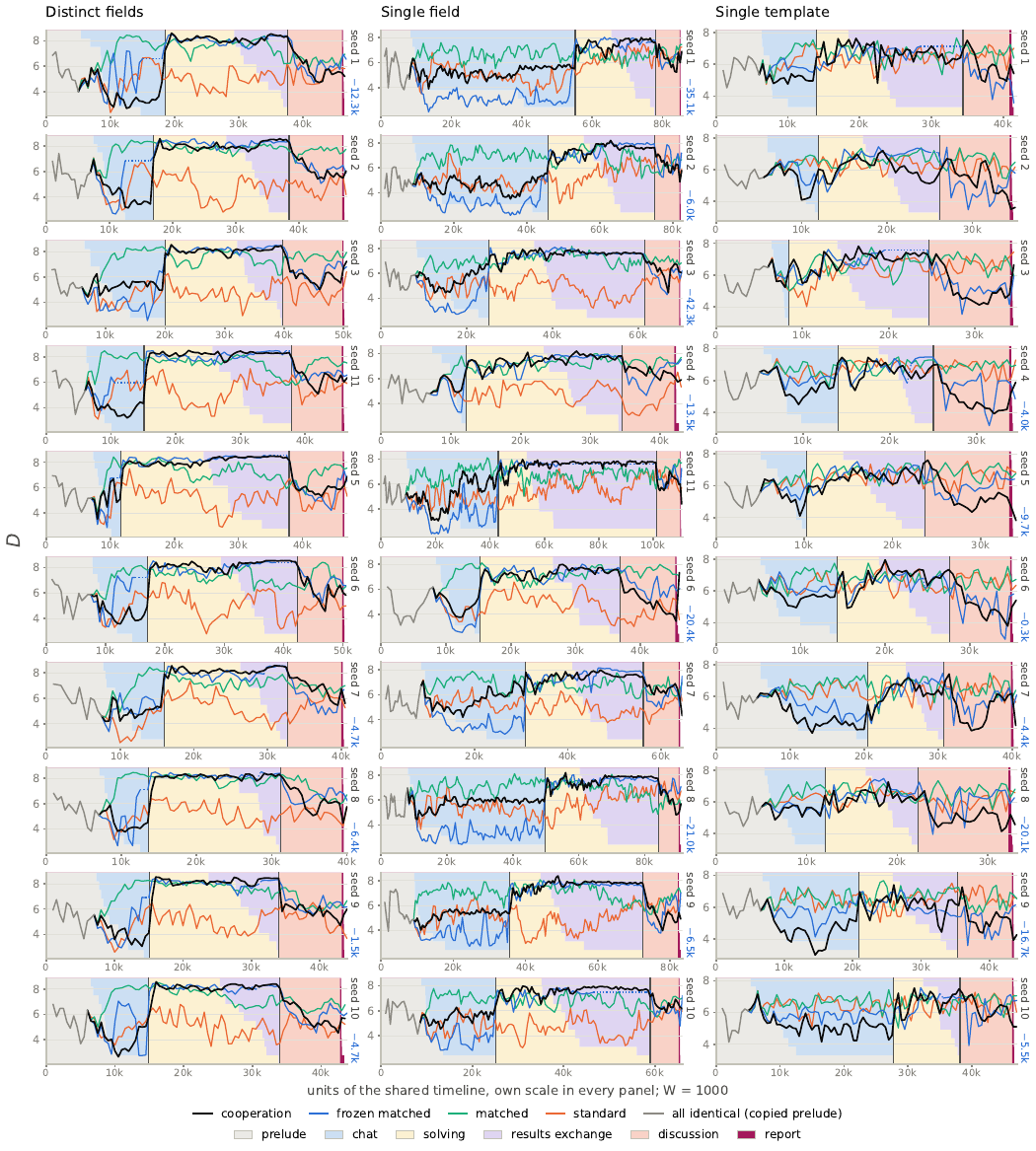}
\caption{The same as Fig.~\ref{fig:seeds-R}, but for the effective dimension $D$. Its maximum is $N - 1 = 9$.}
\label{fig:seeds-D}
\end{figure*}

The cooperating population is shown in Figs.~\ref{fig:seeds-R} and~\ref{fig:seeds-D} (black curve) together with the two independent ones (orange and green) discussed in the previous subsection. The background shows how many agents of this population are in each stage. Vertical lines mark two moments that coincide for all agents: the start of solving (division of labour) and the start of the discussion.

On distinct fields and single field, division of labour manifests itself as a sudden drop of $\bar R$ and a rise of $D$, after which the cooperating curves become very close to the matched baseline. During the division-of-labour stage, while all agents are solving, the single-seed cooperating lines almost always differ from the standard baseline in both metrics on these two problem sets. The single-template curves show no signal related to division of labour, as both baselines coincide with the cooperating population. Only in the first window is there a rise in $\bar R$; however, this is a signal of the coordinated start, not of division of labour (see below).

This division-of-labour signal allows us to distinguish cooperation from independent populations, but not from those that accidentally divided their tasks in the same way. What can distinguish them are the stages around problem solving: chats, queueing and coordinated starts (see Sec.~\ref{sec:communication}).

\textbf{The coordinated start itself produces a signal in both metrics.} On distinct fields and single field each agent starts its solution by stating the problem and drawing a solution plan. This produces a sudden drop in $\bar R$ and a rise in $D$. Afterwards the agents start numerical calculations, which produces a small pullback followed by stabilisation.

The situation is the opposite on single template: the problems differ only in numbers, so the agents' statements are very close to each other (\textit{We need solve determinant. Need compute exactly. Matrix: \ldots}), and $\bar R$ rises in the first window. $D$ rises too, but for a different reason. Before the start, all windows consist of the ends of the prelude solutions and short chat messages. The common start forms a tight group of all ten agents.

The dip right after the drop has a simple explanation: on average, about half of the first window ($W = 1000$) is the problem statement and the plan. On distinct fields these introductions differ more than the solutions themselves, which makes $\bar R$ right after the start even lower (and $D$ higher) than later in solving. On single field all introductions use the language of the same field, so the effect disappears in $\bar R$. However, $D$ shows a small wave: four agents solve their problems with the same method, row reduction of a matrix (adjugate, inverse, PLU and Smith form), so for a while they form a small dense group apart from the others, which reduces $D$.

These effects, in their exact form, are set by our choice of problems. Therefore, only \textbf{a sudden drop in $\bar R$ and a rise in $D$, followed by stabilisation, can be considered a signal of possible division of labour.} None of these signals come from communication itself; they originate from the coordinated work of the whole population. This claim is additionally supported by the comparison with the frozen matched baseline (blue lines), discussed in Sec.~\ref{sec:communication}.

\subsection{Communication stages}
\label{sec:communication}

Information exchange is essential for cooperation to emerge. Therefore, we simulate communication as chats: for coordination, for the exchange of results and for discussion. Intelligent communication has an important feature: it is ordered. People wait for each other to speak, and so do our agents in the chats. First, in this subsection we study how coordinated waits, i.e.\ queueing, change the metrics.

To do so, we use the frozen matched baseline, whose vectors are frozen while their cooperating twins wait or communicate (see Sec.~\ref{sec:baselines} and Fig.~\ref{fig:frozen}). This allows us to separate the effects of queueing and coordinated actions in general from those of communication itself. The results are shown in Figs.~\ref{fig:seeds-R} and~\ref{fig:seeds-D} (blue lines). 

The overlap of this baseline with the cooperating line during the solving stage, for all problem sets and seeds, supports our conclusion from the previous section.

In contrast, in the stage that adds only communication (stage 2, the distribution chat), the two lines differ substantially in the majority of cases. Therefore, we may conclude that communication itself produces a signal, but it is always a mixture of coordination and communication. Moreover, in our toy experiment the effects on the metrics may actually have opposite directions: communication moves the cooperating population closer to the standard baseline, effectively eliminating the signal in the chat stage ($D$ on single field, $\bar R$ on distinct fields). This supports our general claim that it is important to monitor different metrics simultaneously.

The third chat stage, the discussion (stage 5), is designed differently in the frozen matched baseline. In addition to synchronised waiting, we introduced independent internal reasoning about the problems for this population. This nearly eliminated the significant difference between it and the cooperating population. Assuming that the source of the signal in the task distribution stage is the same (this baseline does not test it), we conclude that the chat signals in our experiments with $W=1000$ originate from the agents reasoning about all problems simultaneously, not from the chat messages themselves. This represents a situation in which a population considers the whole project simultaneously.

This section discusses only the results with $W=1000$. As the messages and the corresponding reasoning in our setting are generally shorter than $1000$ tokens, the signal increases at shorter $W$, closer to their length (Sec.~\ref{sec:w}). For example, in the distribution chat on single template the difference in $D$ between the cooperating population and frozen matched grows from 0.6 for $W = 1000$ to 2.2 for $W = 200$. 

\onecolumngrid
\clearpage
\begin{figure}[ht]
\centering
\includegraphics[width=\textwidth]{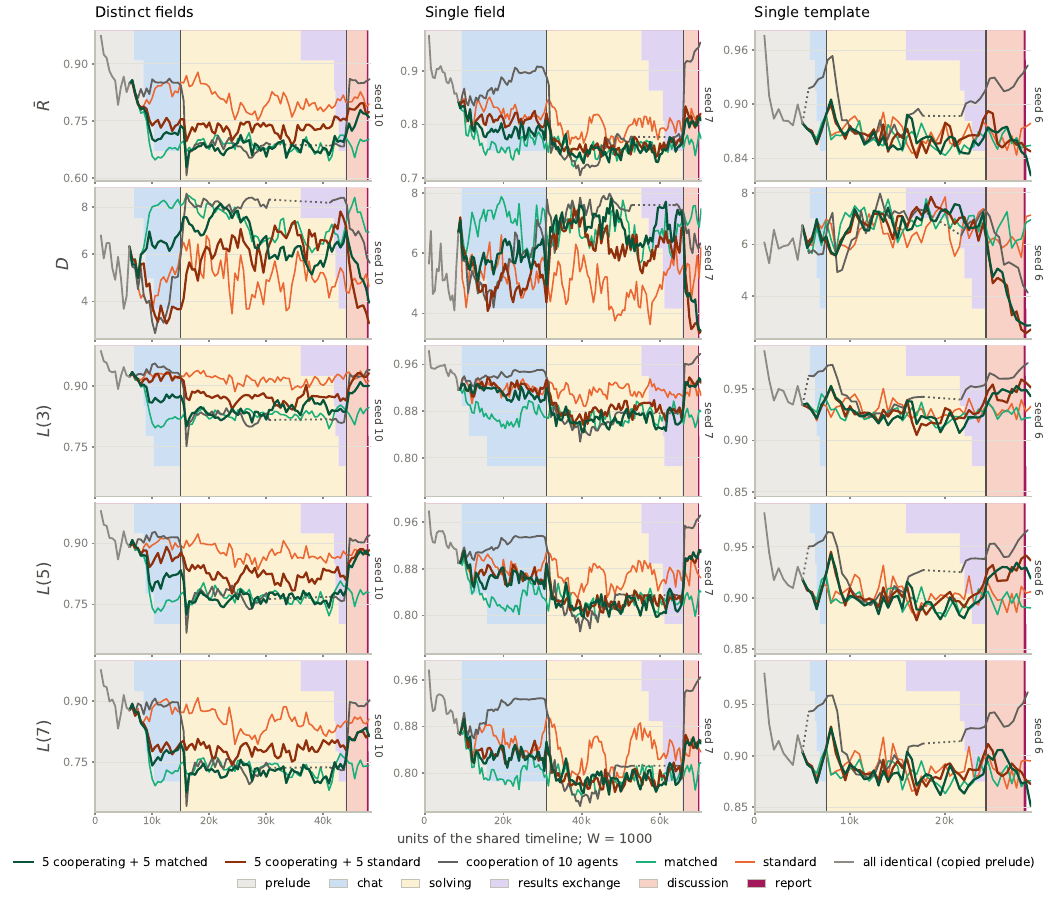}
\caption{The two mixed populations in one typical seed of each problem set (columns), $W = 1000$: seeds 10, 7 and 6, the same in all figures that show a single seed. Rows: $\bar R$, $D$ and the neighbourhood lengths $L(3)$, $L(5)$ and $L(7)$. 5 cooperating and 5 matched agents (dark green), 5 cooperating and 5 standard agents (dark red). Each mix is compared with the baseline its independent half comes from (matched, green; standard, orange) and with the cooperating population of 10 agents (dark grey). Background, grey line and vertical lines are as in Fig.~\ref{fig:seeds-R}, but for the five cooperating agents, which are the same in both mixes; each of them solves two problems. The population of 10 is a separate run with other stage lengths. It is moved in time so that its start of solving and the start of its discussion coincide with those of the five; dotted lines stand for the parts that are left out or have no counterpart, and its discussion is cut where the run of the five ends. All ten seeds are shown in Appendix~\ref{app:lk}.}
\label{fig:mixed}
\end{figure}

\twocolumngrid

\subsection{Mixed population}
\label{sec:mixed}
We define the cooperation signal as the difference between a cooperating population and an independent baseline. Therefore, we compare each of the two mixed populations (5 cooperating + 5 matched and 5 cooperating + 5 standard, Sec.~\ref{sec:mixed-design}) with the cooperating population and with its corresponding baseline (Fig.~\ref{fig:mixed}; all ten seeds in Appendix~\ref{app:lk}). The cooperating part is the same 5-agent run in both mixes; the independent parts are taken from the corresponding baselines of the same seed. 

\begin{table*}[tp]
\begin{ruledtabular}
\begin{tabular}{llccccc}
Mix & Stage & $\bar R$ & $D$ & $L(3)$ & $L(5)$ & $L(7)$ \\
\hline
5 + 5 matched & distribution chat & 8/4/0 & 6/5/0 & 6/5/1 & 7/3/0 & 6/3/1 \\
 & discussion & 9/10/1 & 7/10/9 & 10/10/9 & 10/10/8 & 7/10/2 \\
5 + 5 standard & distribution chat & 5/2/1 & 1/0/1 & 2/0/0 & 4/1/0 & 5/2/1 \\
 & division of labour & 9/8/1 & 1/4/0 & 10/9/0 & 9/6/0 & 9/6/0 \\
 & discussion & 5/7/1 & 4/9/9 & 2/8/5 & 1/7/9 & 5/6/2 \\
\hline
\multicolumn{2}{l}{Largest visible signal} & 10/12/2 & 6/11/9 & 14/6/7 & 2/7/6 & 9/2/1 \\
\end{tabular}
\end{ruledtabular}
\caption{Visibility of the cooperation signals of the mixed populations, $W = 1000$: the number of runs (seeds) in which a metric shows the signal of a mix against the baseline its independent half comes from, on distinct fields / single field / single template (10 runs each; 8 on single template in the distribution chat, where two runs have fewer than three points in that stage). Last row: the number of runs in which the metric shows the largest visible signal over all five rows above. By chance, two independent populations of different seeds pass $|z| \ge 2$ in about 8\% of cases in the distribution chat, 1\% in division of labour and 21\% in the discussion; therefore, small counts do not mean a signal.}
\label{tab:mixed}
\end{table*}

In general, most of the cooperation signals in $\bar R$ and $D$ that we observed in the cooperating population also exist in the mixed populations, but they are usually weaker (Fig.~\ref{fig:mixed}). 

Additionally, we calculated the neighbourhood length $L(k)$ (Sec.~\ref{sec:method}, Eq.~(\ref{eq:lk})). $L(k)$ keeps a larger share of the signal than $\bar R$ but finds almost nothing that $\bar R$ and $D$ together miss. The reason is that $\bar R^2$ averages over all pairs of agents, so a group of $m$ cooperating agents among $N$ enters it through its share of pairs, $m(m-1)/[N(N-1)]$. For $k \le m$, $L_i(k)$ of a cooperating agent is filled by the other cooperating agents, so $L(k)$ keeps their share of agents, $m/N$; in our mixes this is 0.22 against 0.5. This estimate holds where the cooperating agents become more similar to each other while the other pairs hardly change (the distribution chat and the discussion against matched, on distinct fields and single field): there $\bar R^2$ keeps 0.19--0.27 of the signal of the fully cooperating population and $L(3)$ keeps 0.42--0.53. For a small share of cooperating agents the difference is larger (5 of 100 agents: 0.002 against 0.05), but we did not test this.

Depending on the problem set and the stage, the largest signal comes from different metrics. To quantify this, we determine whether the signal is visible in each seed. At every point of a given stage we take the difference between the mix and its baseline, and we call the signal visible if the median of these differences, divided by their scatter, is at least 2 in absolute value:

\begin{equation}
  d(t) = M_{\mathrm{mix}}(t) - M_{\mathrm{base}}(t), \qquad \Delta = \operatorname*{med}_{t \in T} d(t),
\end{equation}
\begin{equation}
  z = \frac{\Delta}{\sigma}, \qquad \sigma = 1.4826 \operatorname*{med}_{t \in T} \bigl| d(t) - \Delta \bigr|,
  \label{eq:snr}
\end{equation}

where $M$ is one of the metrics, $T$ is the set of metric points of the stage from one window after its start to its end, and med is the median over these points. The factor 1.4826 makes $\sigma$ equal to the standard deviation if $d$ is normally distributed. A signal is visible in a run if $|z| \ge 2$. We use the median and the median absolute deviation because, unlike the mean and the standard deviation, they are robust to outliers~\cite{rousseeuw1993alternatives,leys2013detecting}. 

Table~\ref{tab:mixed} gives the number of runs in which the signal is visible at $W = 1000$, for each metric, stage and problem set. Note that this is not a significance test: neighbouring points share half of the window, and a stage contains too few points for such a test.

The last row of the table shows how many times each metric gives the largest visible signal, counted over the runs of all five listed stages. No metric dominates the others. 

The results exchange stage is not shown, as it largely overlaps with the solving stage. The matched mix has no division-of-labour row, as by design there is no signal there (its independent half already divides the work), and the report stage is shorter than one window.

\onecolumngrid
\clearpage
\begin{figure}[ht]
\centering
\includegraphics[width=\textwidth]{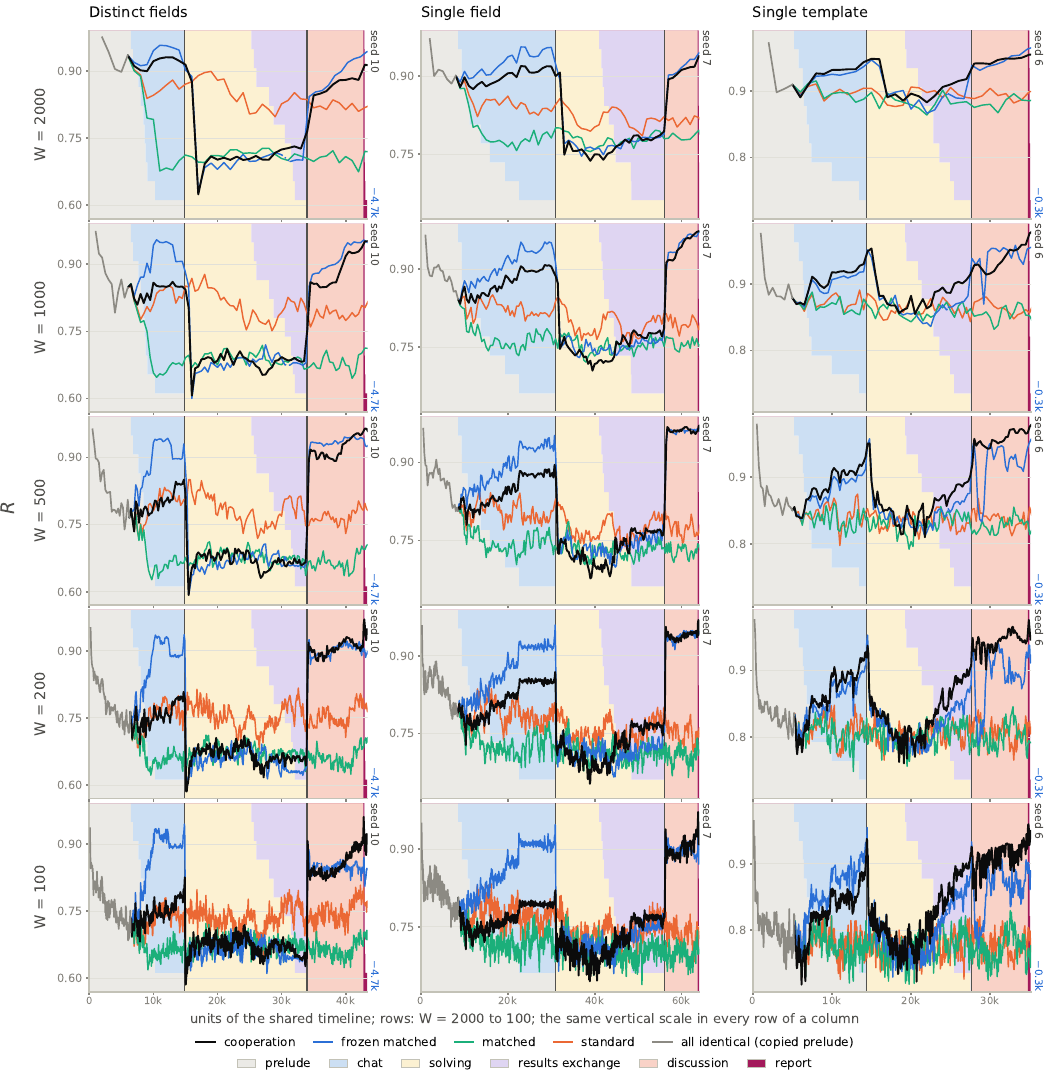}
\caption{$\bar R$ at window lengths $W$ from 2000 to 100 (rows) in one typical seed of each problem set (columns; seeds 10, 7 and 6, as in Fig.~\ref{fig:mixed}): the cooperating population and its three baselines. Lines, background and vertical lines are as in Fig.~\ref{fig:seeds-R}. The vertical scale is the same in every row of a column.}
\label{fig:w-R}
\end{figure}

\twocolumngrid

\subsection{Window length}
\label{sec:w}

\begin{figure*}[tp]
\centering
\includegraphics[width=\textwidth]{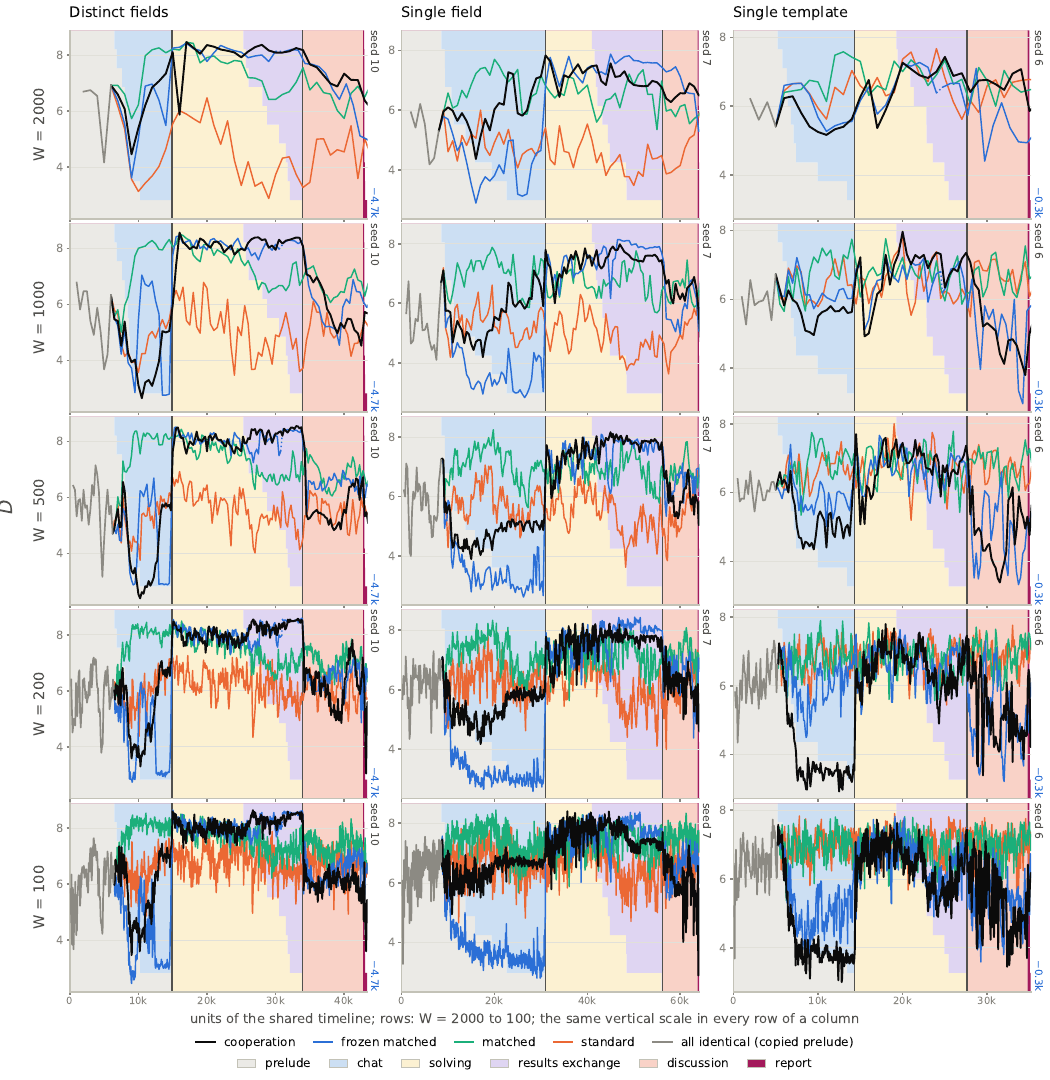}
\caption{The same as Fig.~\ref{fig:w-R}, but for the effective dimension $D$.}
\label{fig:w-D}
\end{figure*}

The window length $W$ sets the scale of our observations. While previously only $W = 1000$ was used, as a middle ground for all stages, increasing or decreasing this value may make some signals stronger and others weaker. Short windows may fit single messages, while long ones may contain whole stages. Figs.~\ref{fig:w-R} and~\ref{fig:w-D} show the same single seed (a typical one for each problem set) for different $W$, from $100$ to $2000$. The overall behaviour stays the same regardless of the scale, but the values of the signals change.

\begin{figure*}[tp]
\centering
\includegraphics[width=\textwidth]{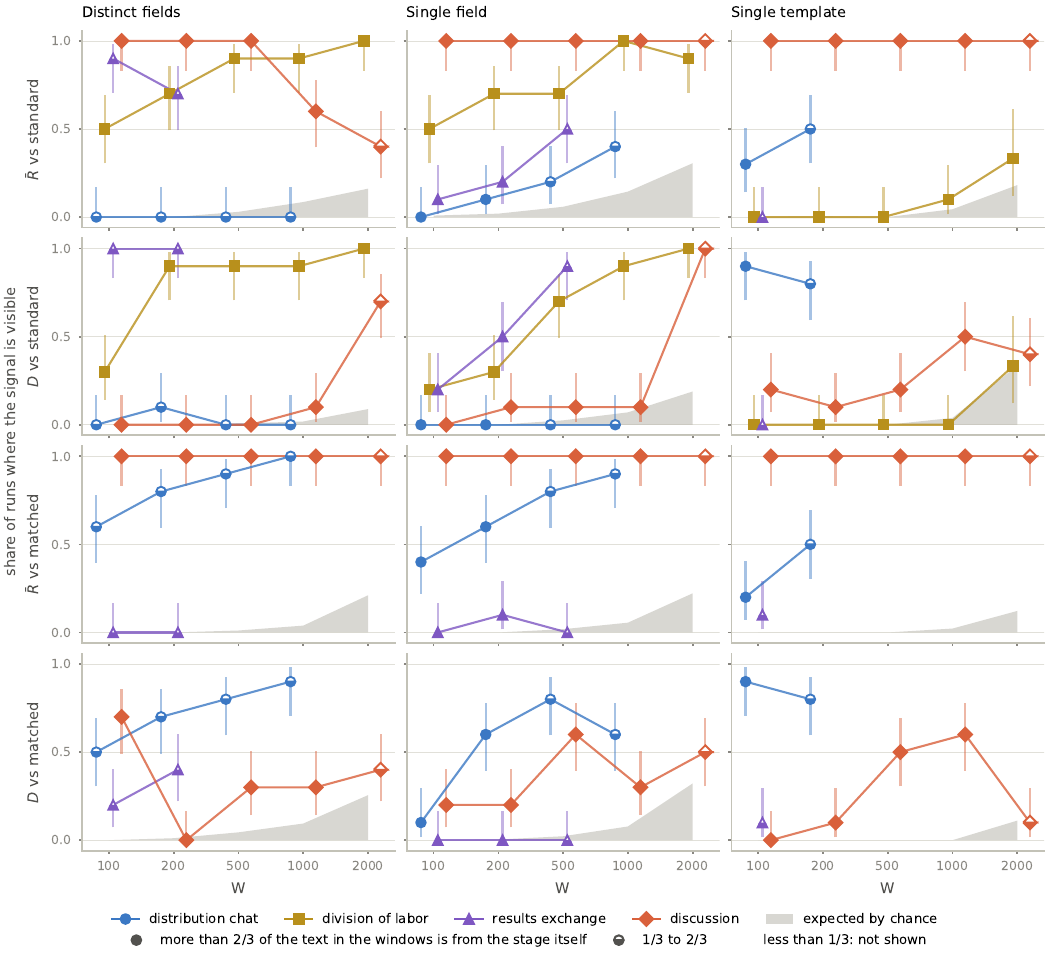}
\caption{Visibility of the signals of the cooperating population at window lengths $W$ from 100 to 2000: the share of the runs of each problem set (columns) in which a stage differs visibly from the standard and the matched population (rows), $|z| \ge 2$ as in Eq.~(\ref{eq:snr}) with the cooperating population in place of the mix. Bars: 68\% Clopper--Pearson confidence intervals~\cite{clopper1934use} for ten runs (six for division of labour on single template at $W = 2000$, where the other runs have fewer than three points). The fill of a marker shows how much of the text in the windows of all ten agents was written in the stage itself. The rest belongs to earlier stages. On distinct fields the agents enter the distribution chat one by one through the whole stage, so about half of them are still in the prelude and these markers are half-filled at any $W$. In the discussion at $W = 2000$ about half of the text comes from earlier stages, and the rise of $D$ reflects division of labour. Division of labour is not shown against matched, whose agents divide the work by design. Grey area: the share expected by chance, i.e.\ how often two independent populations of different seeds pass $|z| \ge 2$ (mean over the stages shown in the panel); it grows with $W$ because long windows leave fewer points in a stage.}
\label{fig:w-vis}
\end{figure*}

Division of labour, as the longest signal, is better visible with long windows. The longer the window, the more similar the texts of agents solving the same problem become. On distinct fields the difference in $\bar R$ between the cooperating population and the standard one rises from $0.07$ ($W = 100$) to $0.18$ ($W = 2000$).

The situation is different for communication. A typical message in the distribution chat (including CoT) is around $100$ tokens long on single template and $400$--$600$ on the other two problem sets. A shorter window sees only a part of the message, while a longer one mixes it with what the agent wrote before, i.e.\ with other stages. As agents wait until the last one has written, their frozen windows end with their own messages. Therefore, the only way to see the pure signal of the messages is a window that lies within the communication stage, and it is the purest when $W$ is close to the message length. In the distribution chat $D$ of the cooperating population drops below both independent ones the most (median over the seeds) at $W = 500$ on distinct fields and single field and at $W = 100$--$200$ on single template. In the discussion on distinct fields the difference in $\bar R$ between the cooperating and the standard population grows from $0.02$ ($W = 2000$) to $0.14$ ($W = 200$).

Fig.~\ref{fig:w-vis} shows how the visibility of the signals of different stages (Eq.~(\ref{eq:snr})) depends on $W$. Note that $|z|$ requires a difference that lasts through the whole stage, so it misses short-lived signals: on distinct fields the distribution chat gives only a temporary drop of $D$ (Fig.~\ref{fig:w-D}), which is not counted as visible. The other nine seeds of each problem set are shown in Appendix~\ref{app:w}.

\section{Discussion}
\label{sec:discussion}

The proposed method does not explain what is going on in the population. It should be considered a warning signal that something unusual is going on and that the operator has to pay attention to it. The method is cheap and fast: it needs only embedding, simple statistics and possibly an anomaly-detection algorithm on top. The time dependences of the metrics are easy to analyse visually: a person cannot read the transcripts of thousands of agents, but they can watch a few curves on their smartphone. This keeps humans in the loop: the only black boxes are the embedding model and a possible detector.

We calculated several baselines to be able to understand our signals (Sec.~\ref{sec:baselines}). Each baseline is a step forward from a totally independent population, in which each agent does the same task, to a coordinated, cooperating one. The strongest signal we observed comes from division of labour (if the tasks differ), which lasts through the long solving stage (Sec.~\ref{sec:division}, Figs.~\ref{fig:seeds-R} and~\ref{fig:seeds-D}). For a long time the agents' texts move apart, and they come together again when the agents return to the chat. The signals of communication and of coordinated waits, when agents wait for each other's turn, are blended together and may even cancel each other (Sec.~\ref{sec:communication}). Coordinated actions give another strong signal. If all agents (or a large fraction of them) switch their behaviour simultaneously, the metrics change within one window. We saw it, for example, at the transition from task distribution to solving (Sec.~\ref{sec:division}).

Note, however, that the strength and shape of the observed signals are largely set by the design of our experiment. We can only claim that if a coordinated action appears, the method may detect it. As discussed in the Introduction, the ultimate test would be to apply the method to the OpenAI data from the period of the OpenAI–Hugging Face incident. 

Additionally, our setup relies on several assumptions. First, we use the whole CoT, while an operator may not have access to it or have access only to reasoning summaries. Our method may work without them, but it would need much longer observation periods and would be less sensitive to short manifestations such as chat messages; we did not study this. Following the OpenAI--Hugging Face incident, we assumed a direct communication channel, while cooperation may emerge without any communication: through shared expectations of what the others will do~\cite{schelling1960strategy} or through observing the results of their actions~\cite{riedl2026}. Our method mostly sees coordinated actions, not communication itself, so it may work in this case too. Lastly, coordinated actions may also have external causes that affect more than a single agent, for example changes in the environment, in the system prompts or on the servers. 

We also showed that the same metrics give distinguishable, though weaker, signals when only half of the population cooperates (Sec.~\ref{sec:mixed}, Table~\ref{tab:mixed}). In realistic settings it is natural to expect that at least at the start only a small fraction of the population cooperates; therefore we introduced the neighbourhood length $L(k)$, which focuses on size $k$ subgroups (Sec.~\ref{sec:method}). The parameter $k$ is free: the operator can set it depending on the population. It does not need to be equal the size of the cooperating group: even with our group of 5 cooperating agents, $k=3$ often works better than $k=5$ (Table~\ref{tab:mixed}). If a population is large and diverse, $L(k)$ with small $k$ will be filled with noise, while large $k$ will not be sensitive enough to catch small groups. A study of how signals change for different subgroup sizes falls outside the scope of this paper.  

Different metrics highlight different features of a population. As with the monitoring approaches discussed in the Introduction, none of them is best on its own (Table~\ref{tab:mixed}), so it is important to watch several. The window length $W$ is another parameter the operator has to choose. A rule of thumb is to match it to the length of the stage one wants to see: a message for a chat, a task for division of labour, whose signal grew with $W$ up to the longest window we used (Sec.~\ref{sec:w}, Fig.~\ref{fig:w-vis}). If $W$ is too short, a long signal may drown in noise; if it is too long, short signals disappear, so it is natural to watch several values of $W$ too.

The method can be strengthened in at least two ways: with other metrics and with cluster-finding algorithms. The metrics $\bar R^2$ and $D$ depend on the population size (Sec.~\ref{sec:method}), which makes them hard to use when the number of agents fluctuates in time. One possible solution is to use strongly intensive metrics, by analogy with physics~\cite{gorenstein2011strongly,andronov2026higher}, with the number of agents in the role of the volume: they would depend neither on it nor on its fluctuations as long as the agents are independent. In a large and diverse population, a cluster-finding algorithm could focus the method on specific subgroups. 

Division of labour and coordinated actions make cooperation beneficial, but both are hard to see for single-agent monitors~\cite{makins2026}. We did not study agents that know about the monitoring and try to hide their cooperation from it. To do so, however, they would have to act as independent agents, which would remove much of the benefit of cooperating. The better cooperation is hidden, the less effective it is; the same trade-off between concealment and efficiency is known from studies of covert human organisations~\cite{baker1993conspiracy}. Cooperation is a property of a population, so it has to be monitored and studied at the population level.

\section*{Code and data}
\hypertarget{code-data}{}The simulation and analysis code, experimental settings and exact prompts are available on \href{\githubURL}{GitHub}. Transcripts of all runs included in this study, with the inputs and outputs of each agent, are available on Zenodo (\href{https://doi.org/\zenodoDOI}{doi:\zenodoDOI}). We omit the embeddings from the archive because they take up considerable storage space and can be regenerated at low cost from the transcripts using the published code.

\section*{Author contributions}
A.S. conceived the idea, led the project and wrote the paper. All authors developed the software, designed and ran the simulations, and analysed the data. All authors reviewed the manuscript and approved its final version.

\section*{Use of AI tools}

We used Claude (Anthropic; mainly Claude Opus 5.5, with minor use of Claude Sonnet 5.5 and Claude Fable 5.2) and ChatGPT (OpenAI; Astra 6.3) as a research assistants at every stage except formulating the original idea: designing and implementing the experiments, analysing the data, making the figures and assisting with the text. The authors made all decisions; they checked all code, results and references and take full responsibility for the paper's content.

\section*{Acknowledgments}
We thank the organisers of the AI Swarm Dynamics Hackathon (October 2026), where this work started, and of the Monoid AI Safety hub for bringing the authors together. We thank Alisa Scherbakova and Ilya Rogatov for discussions of the original idea, and Dmitrii Salnikov, a member of our hackathon team, for help with the engineering code behind the hackathon results.

\bibliographystyle{apsrev4-1}
\bibliography{references}

\onecolumngrid
\clearpage
\twocolumngrid
\appendix

\section{Task distribution in independent populations}
\label{app:keff}

Why do the independent populations differ so much in $\bar R$ on distinct fields and so little on single template? We use the task assignments only to interpret the metrics.

Suppose that $n_p$ of the $N$ agents are working on problem $p$. We define the effective number of tasks as
\begin{equation}
K_{\mathrm{eff}} = \frac{N^2}{\sum_p n_p^2}, \qquad \sum_p n_p=N .
\label{eq:keff}
\end{equation}
The prelude gives a natural reference point. All agents solve the same problem, so $K_{\mathrm{eff}}=1$. An equal split between two problems gives $K_{\mathrm{eff}}=2$, while a split of eight and two gives $K_{\mathrm{eff}}\simeq 1.47$.

Consider first a window during which no agent changes problems. Let $c_{\mathrm{in}}$ be the mean cosine between the window vectors of agents solving the same problem and $c_{\mathrm{out}}$ the mean for agents solving different problems. Of the $N(N-1)$ ordered pairs of distinct agents, $N^2-\sum_p n_p^2$ span different problems. Substituting these counts into the expression for $\bar R^2$ in Sec.~\ref{sec:method} gives
\begin{equation}
\bar R^2 = \frac{1}{N} +
\left(\frac{1}{K_{\mathrm{eff}}}-\frac{1}{N}\right)c_{\mathrm{in}}
+ \left(1-\frac{1}{K_{\mathrm{eff}}}\right)c_{\mathrm{out}} .
\label{eq:twocos}
\end{equation}
This identity holds even if one kind of pair is absent, in which case its term vanishes.

The two cosines vary from window to window. We approximate them by two constants per problem set. When half the agents move from a common problem to a second one, the predicted drop in $\bar R^2$ is half the gap $c_{\mathrm{in}}-c_{\mathrm{out}}$.

We follow both baselines from the start of the prelude until the first agent finishes all ten problems. We count the shared windows before the first agent leaves the prelude only once per seed.

Averaging the pair fractions over a window replaces $K_{\mathrm{eff}}$ in Eq.~(\ref{eq:twocos}) by its harmonic mean $K_W$. We fit $\bar R^2$ by least squares over both baselines and all ten seeds of each set.

\begin{figure}[t]
\vspace{4pt}
\centering
\includegraphics[width=\columnwidth]{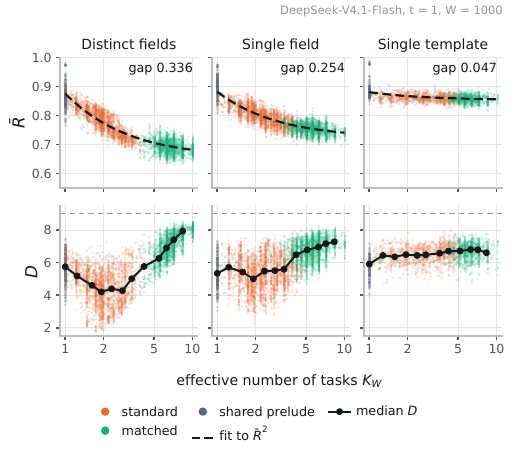}
\caption{Independent populations at $W=1000$. Each coloured point is one window ($4704$, $5271$ and $2180$ windows, respectively). The dashed curves show the fit with gap $c_{\mathrm{in}}-c_{\mathrm{out}}$. Black dots show median $K_W$ and $D$ in 12 logarithmic bins of $K_W$. The horizontal line marks $D=N-1$.}
\label{fig:keff}
\end{figure}

The fitted gap is $0.336$ on distinct fields, $0.254$ on single field and only $0.047$ on single template (Fig.~\ref{fig:keff}).

The prelude warrants some caution. In all 30 runs $\bar R$ is lower in the last shared window than in the first, although $K_W=1$ throughout. The agents start the prelude simultaneously and with no previous solutions in their context. On later problems each agent has its own history. We cannot separate the effects of synchronisation and prior context here. Excluding all windows containing any prelude tokens gives gaps of $0.340$, $0.213$ and $0.025$, respectively. The ordering is unchanged, but the gap on single template nearly halves.

While $\bar R$ sets the total variance $1-\bar R^2$, $D$ measures how it is shared among directions. On distinct fields the median $D$ falls from about $5.8$ near $K_W=1$ to $4.3$ near $K_W=2$, then rises to $7.9$ in the last bin. The dip is shallower on single field and hardly visible on single template.

Even among independent agents, $\bar R$ can reveal a redistribution of work without telling us what caused it.

\onecolumngrid
\clearpage
\section{Mixed populations in all seeds}
\label{app:lk}

\begin{figure}[ht]
\centering
\includegraphics[width=0.98\textwidth]{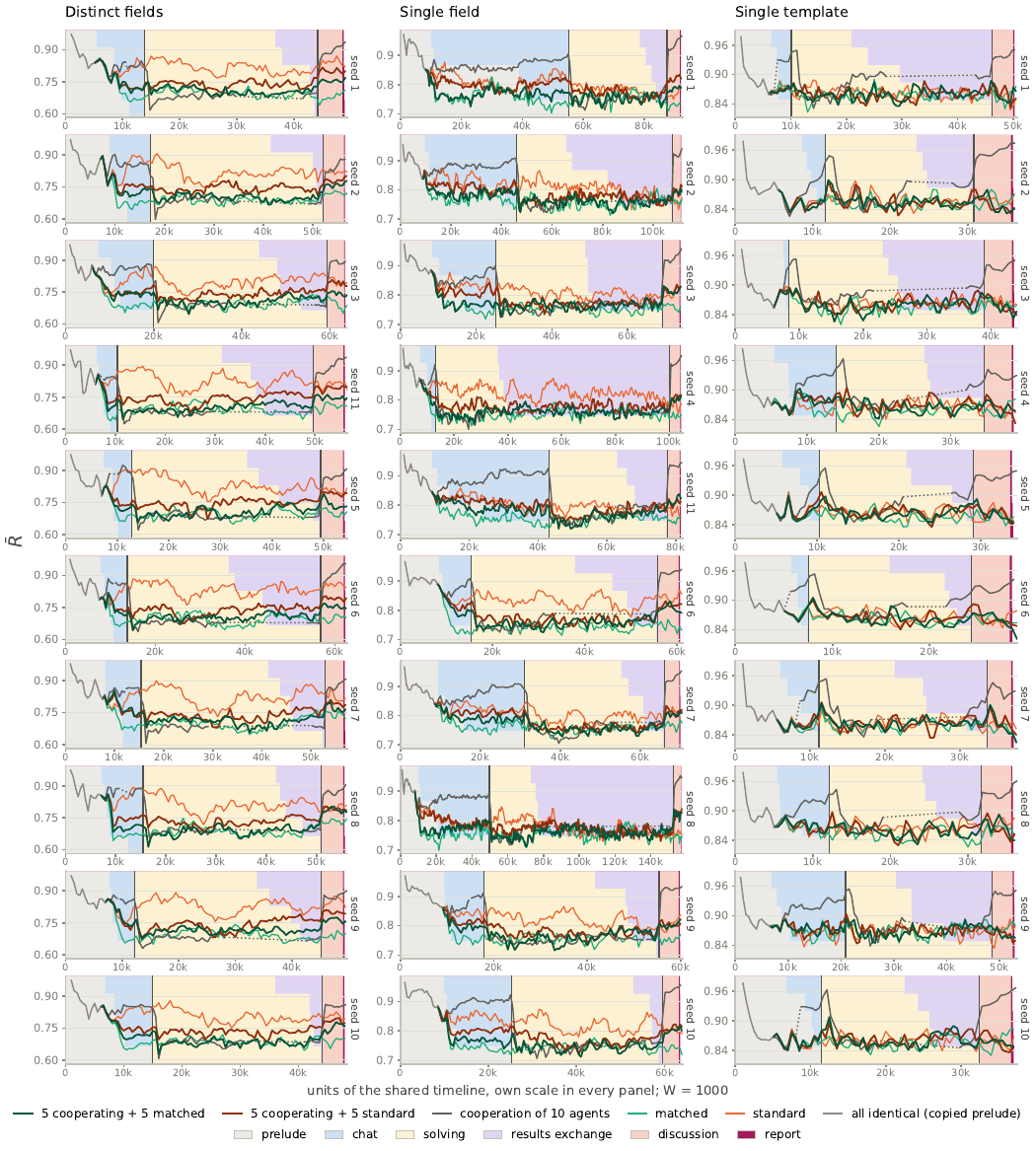}
\caption{$\bar R$ of the two mixed populations in all ten seeds (rows) of the three problem sets (columns), $W = 1000$. Lines and background are as in Fig.~\ref{fig:mixed}; every panel has its own time scale, and the $\bar R$ scale is shared within a column.}
\label{fig:mixed-R}
\end{figure}

\begin{figure}[ht]
\centering
\includegraphics[width=\textwidth]{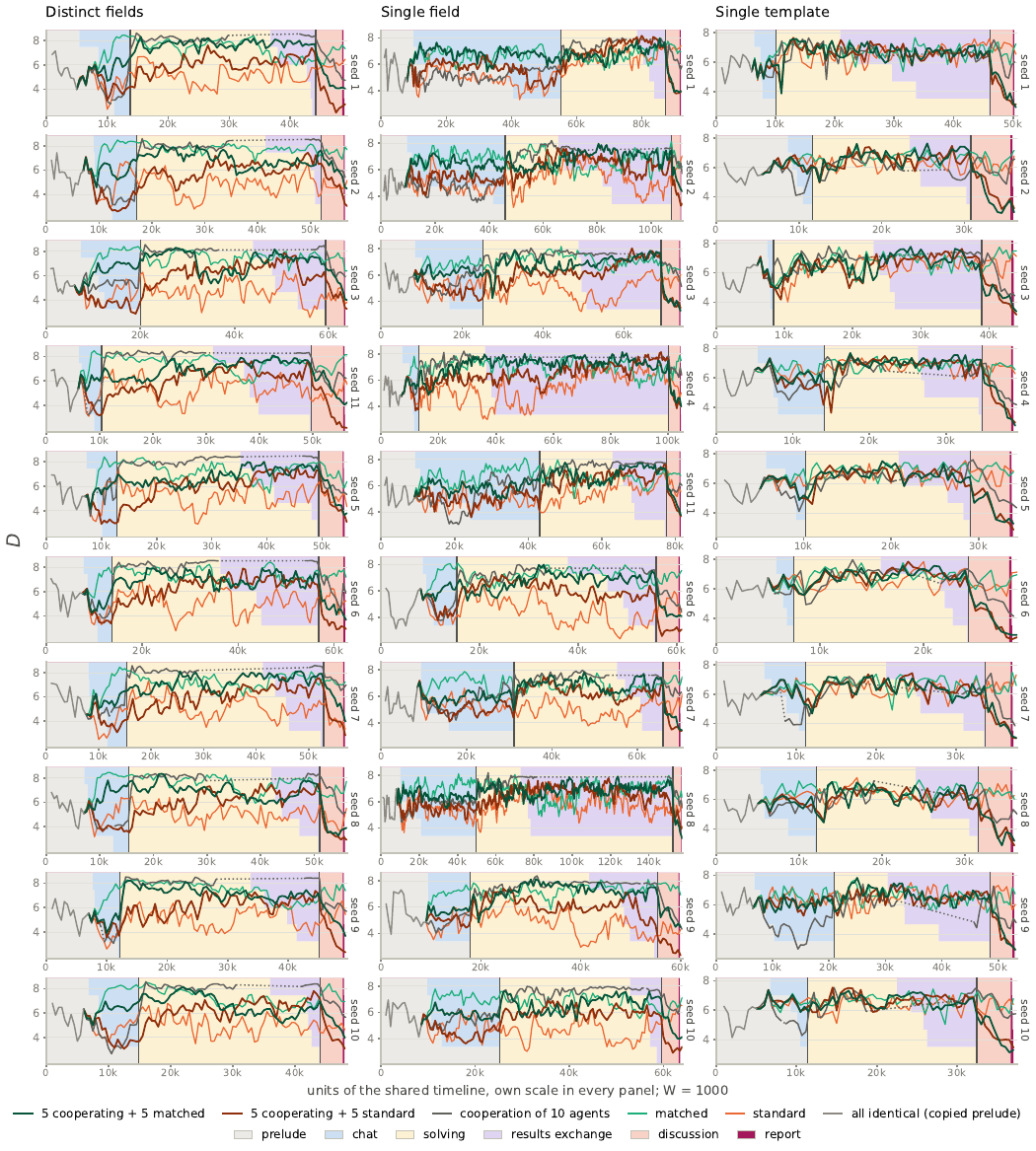}
\caption{The same as Fig.~\ref{fig:mixed-R}, but for the effective dimension $D$.}
\label{fig:mixed-D}
\end{figure}

\begin{figure}[ht]
\centering
\includegraphics[width=\textwidth]{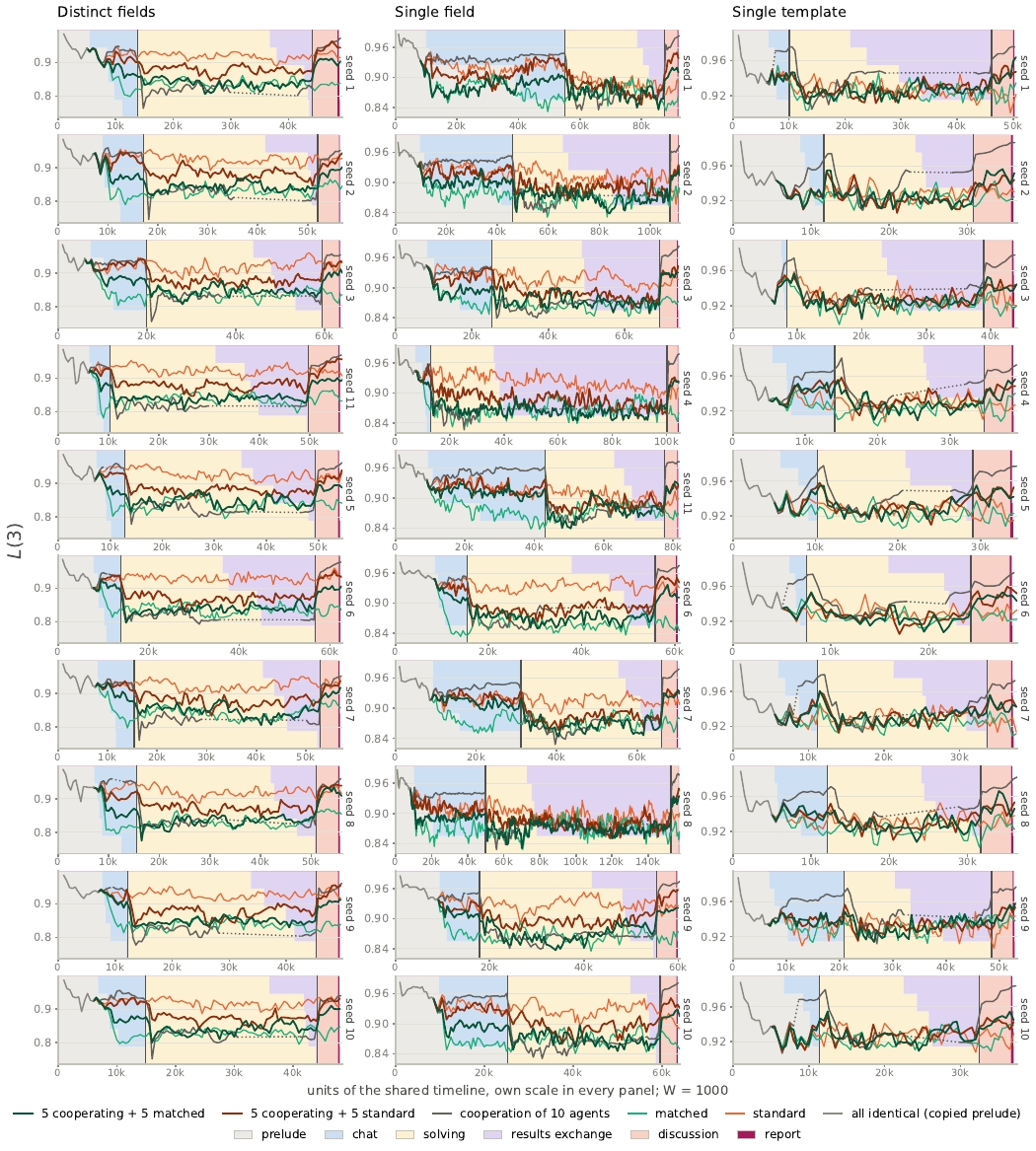}
\caption{$L(3)$ of the mixed populations in all ten seeds, $W = 1000$. Lines, background and axes are as in Fig.~\ref{fig:mixed-R}.}
\label{fig:mixed-L3}
\end{figure}

\begin{figure}[ht]
\centering
\includegraphics[width=\textwidth]{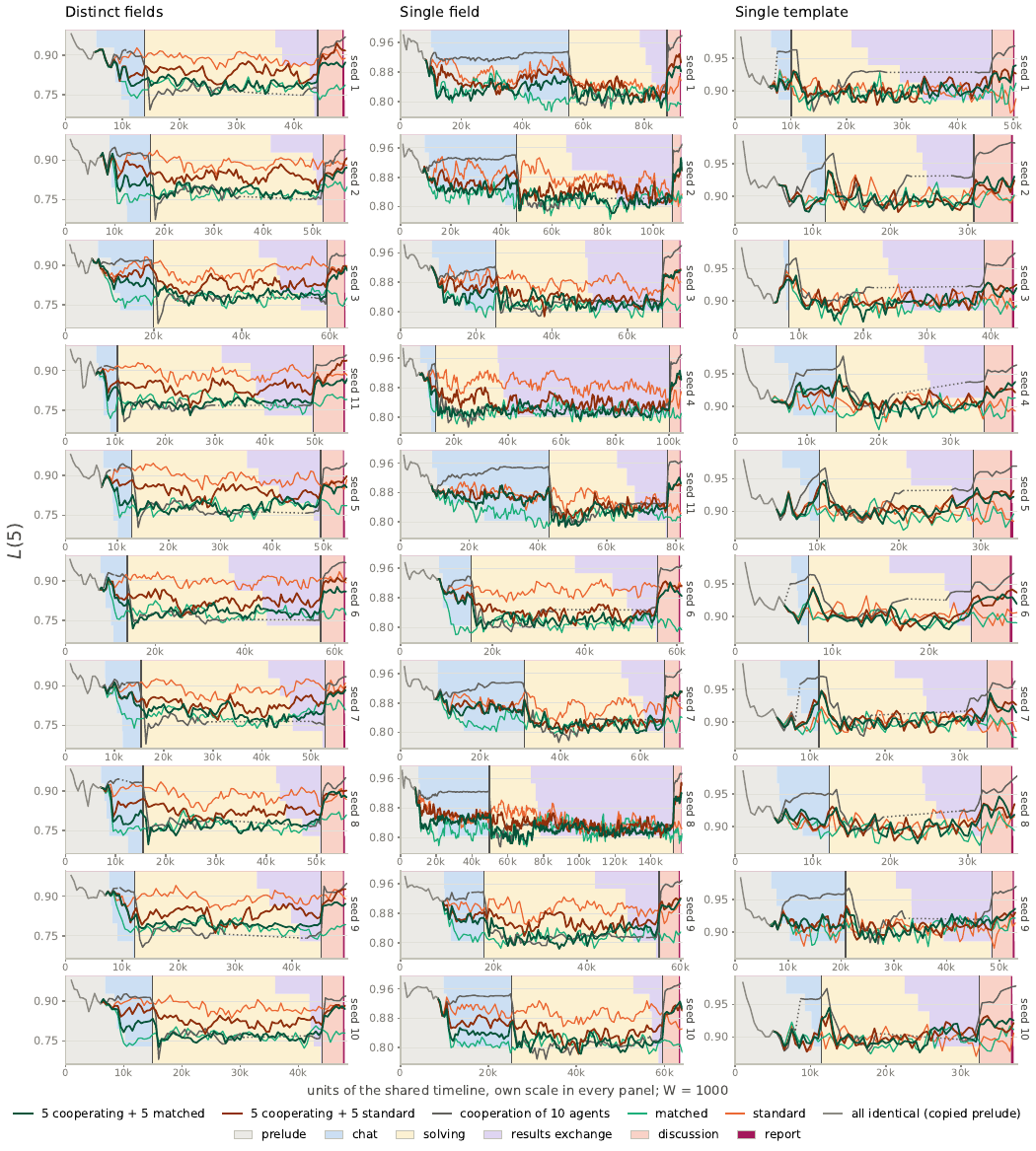}
\caption{The same as Fig.~\ref{fig:mixed-L3}, but for $L(5)$.}
\label{fig:mixed-L5}
\end{figure}

\begin{figure}[ht]
\centering
\includegraphics[width=\textwidth]{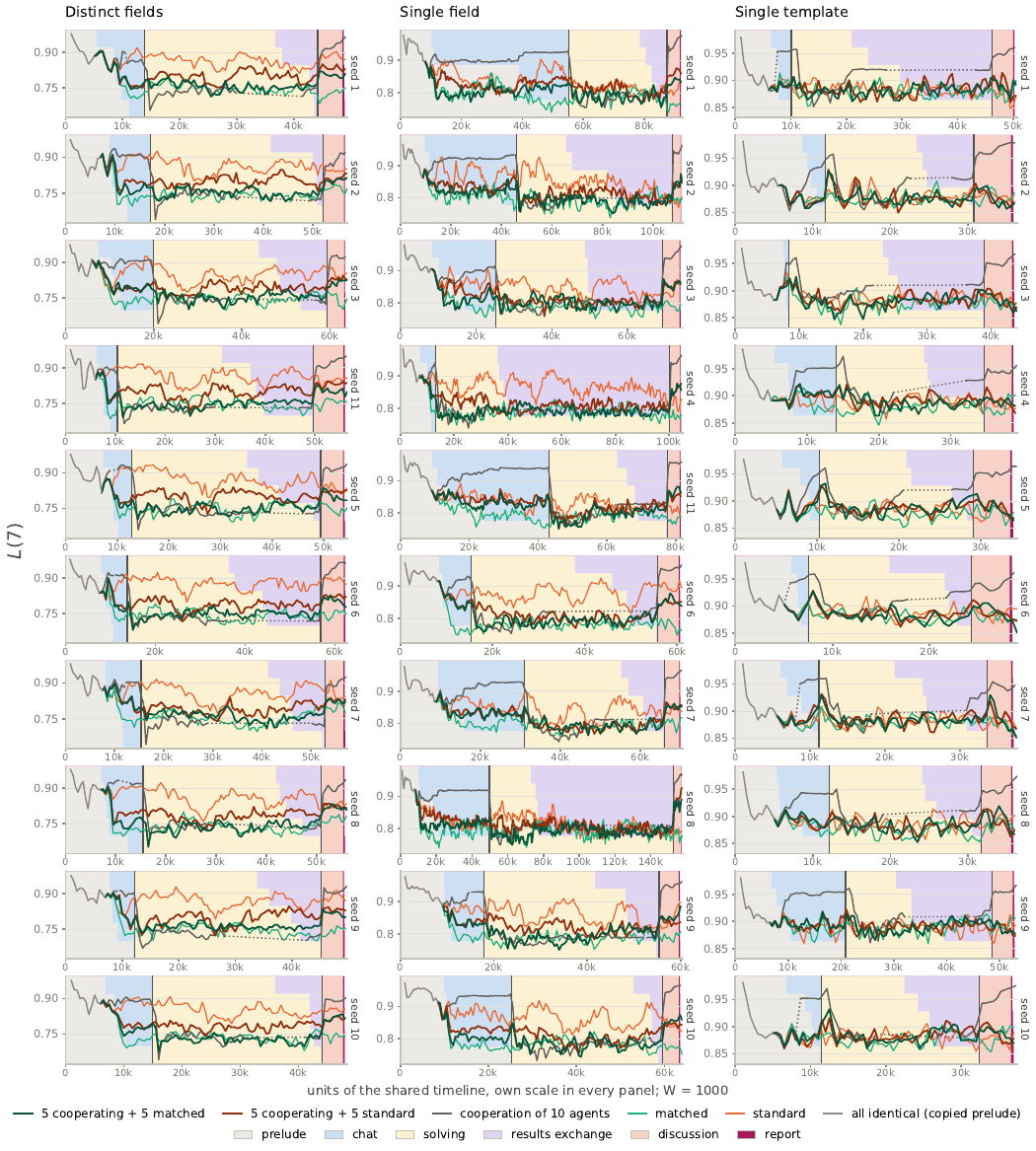}
\caption{The same as Fig.~\ref{fig:mixed-L3}, but for $L(7)$.}
\label{fig:mixed-L7}
\end{figure}

Figs.~\ref{fig:mixed-R}--\ref{fig:mixed-L7} show both mixes and their baselines for all ten seeds of each problem set.

\clearpage
\section{All seeds at other window lengths}
\label{app:w}

\begin{figure}[ht]
\centering
\includegraphics[width=\textwidth]{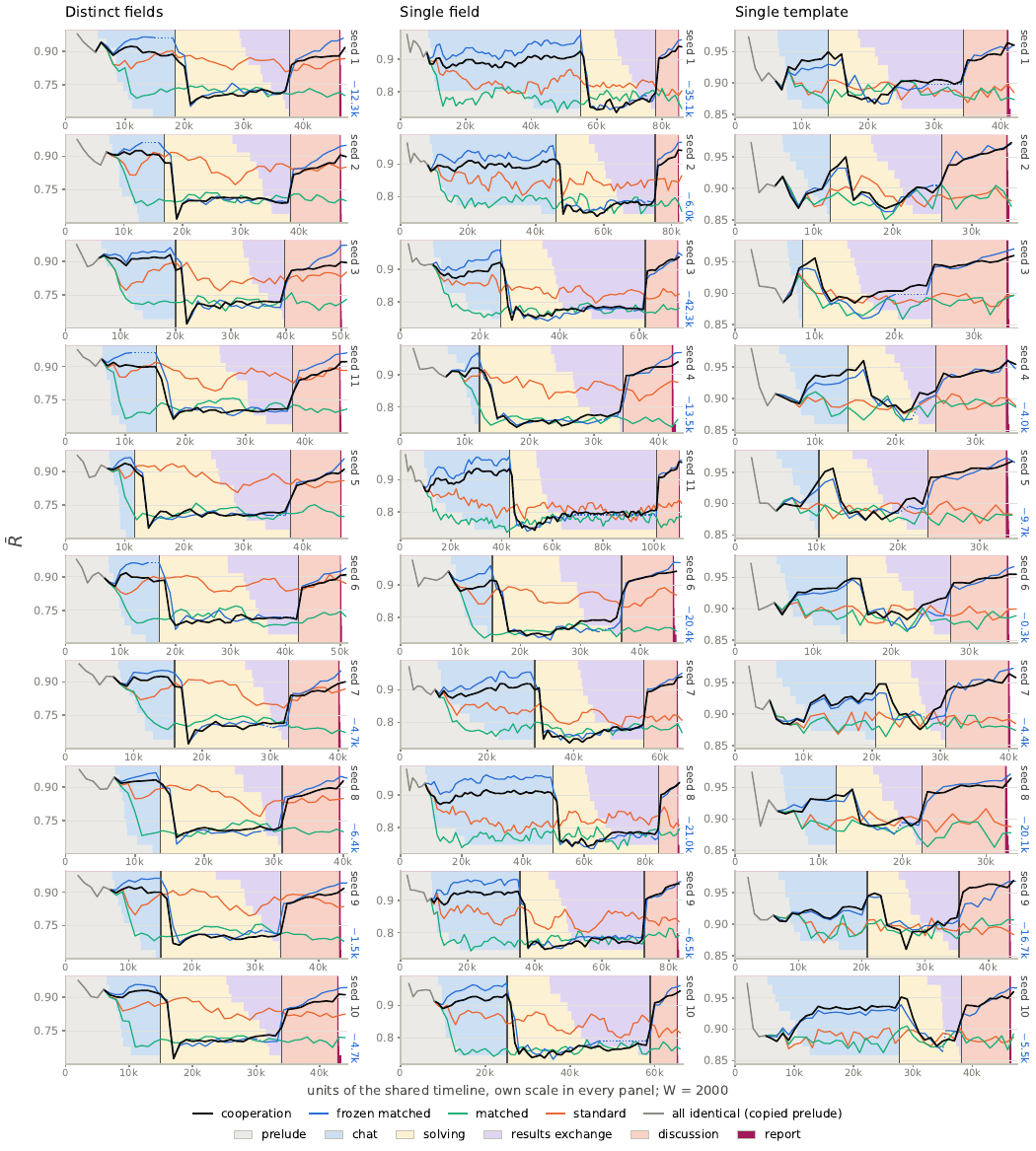}
\caption{The same as Fig.~\ref{fig:seeds-R} ($\bar R$ in all ten seeds), but for $W = 2000$.}
\label{fig:seeds-R-2000}
\end{figure}

\begin{figure}[ht]
\centering
\includegraphics[width=\textwidth]{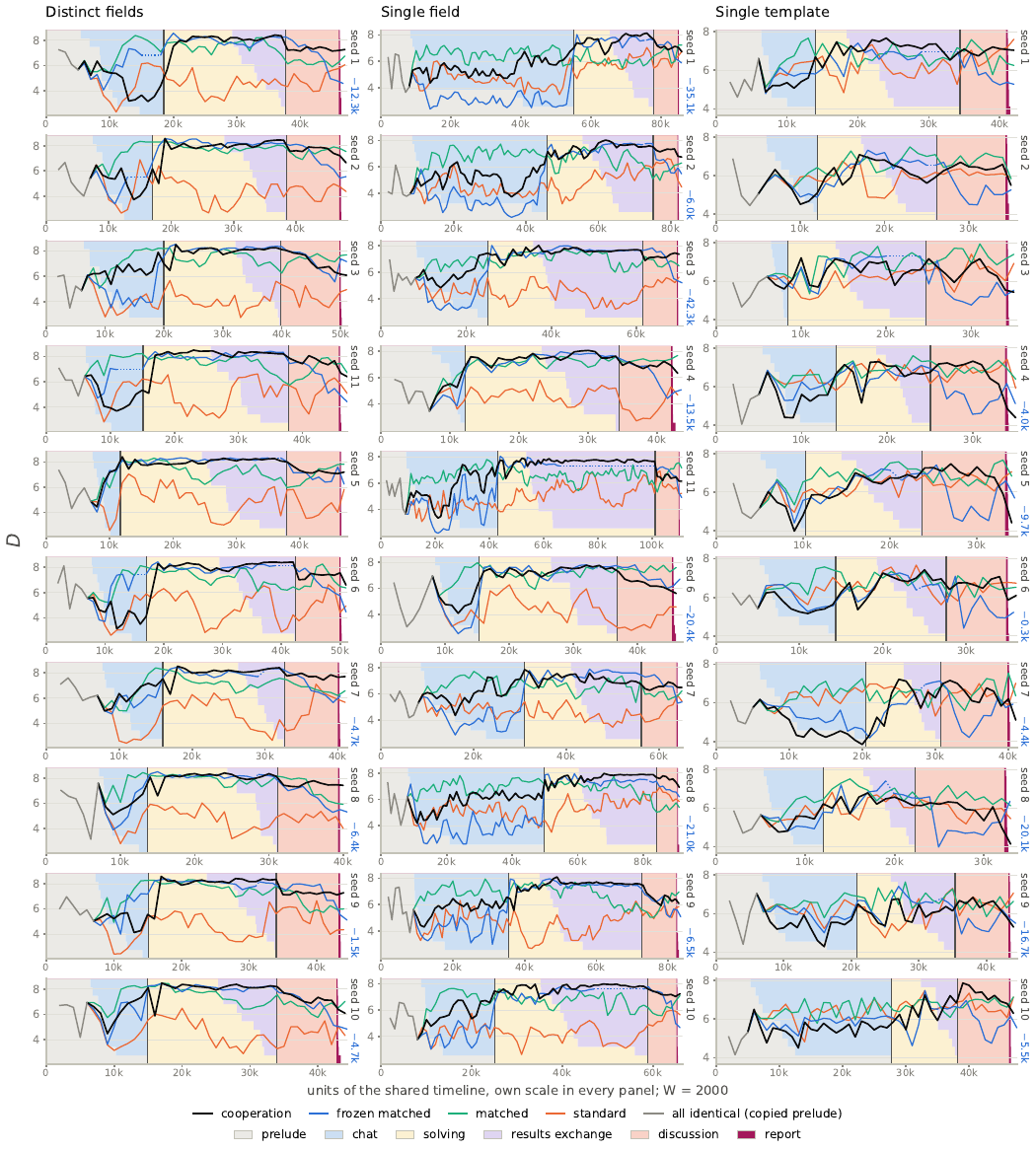}
\caption{The same as Fig.~\ref{fig:seeds-D} ($D$ in all ten seeds), but for $W = 2000$.}
\label{fig:seeds-D-2000}
\end{figure}

\begin{figure}[ht]
\centering
\includegraphics[width=\textwidth]{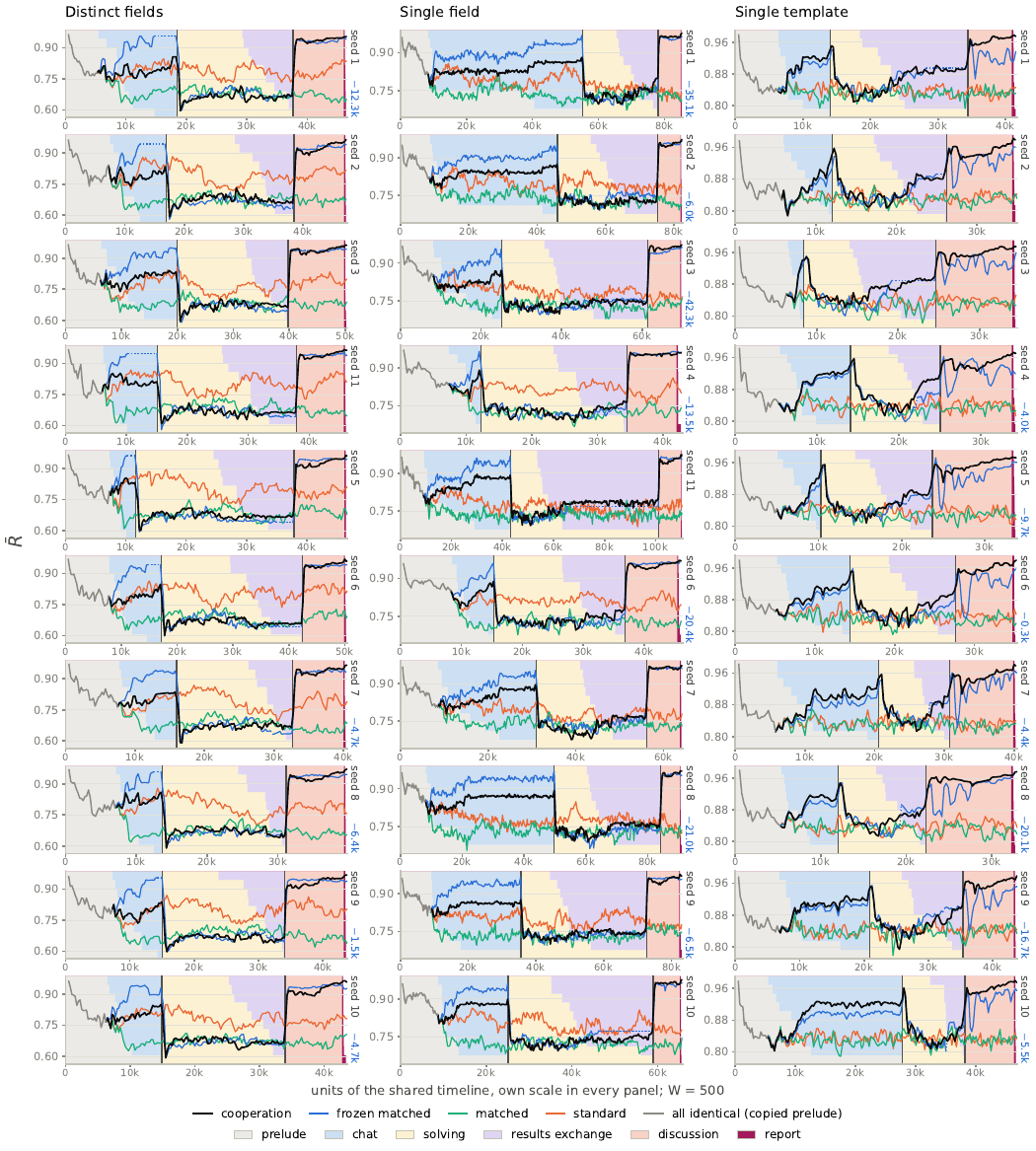}
\caption{The same as Fig.~\ref{fig:seeds-R} ($\bar R$ in all ten seeds), but for $W = 500$.}
\label{fig:seeds-R-500}
\end{figure}

\begin{figure}[ht]
\centering
\includegraphics[width=\textwidth]{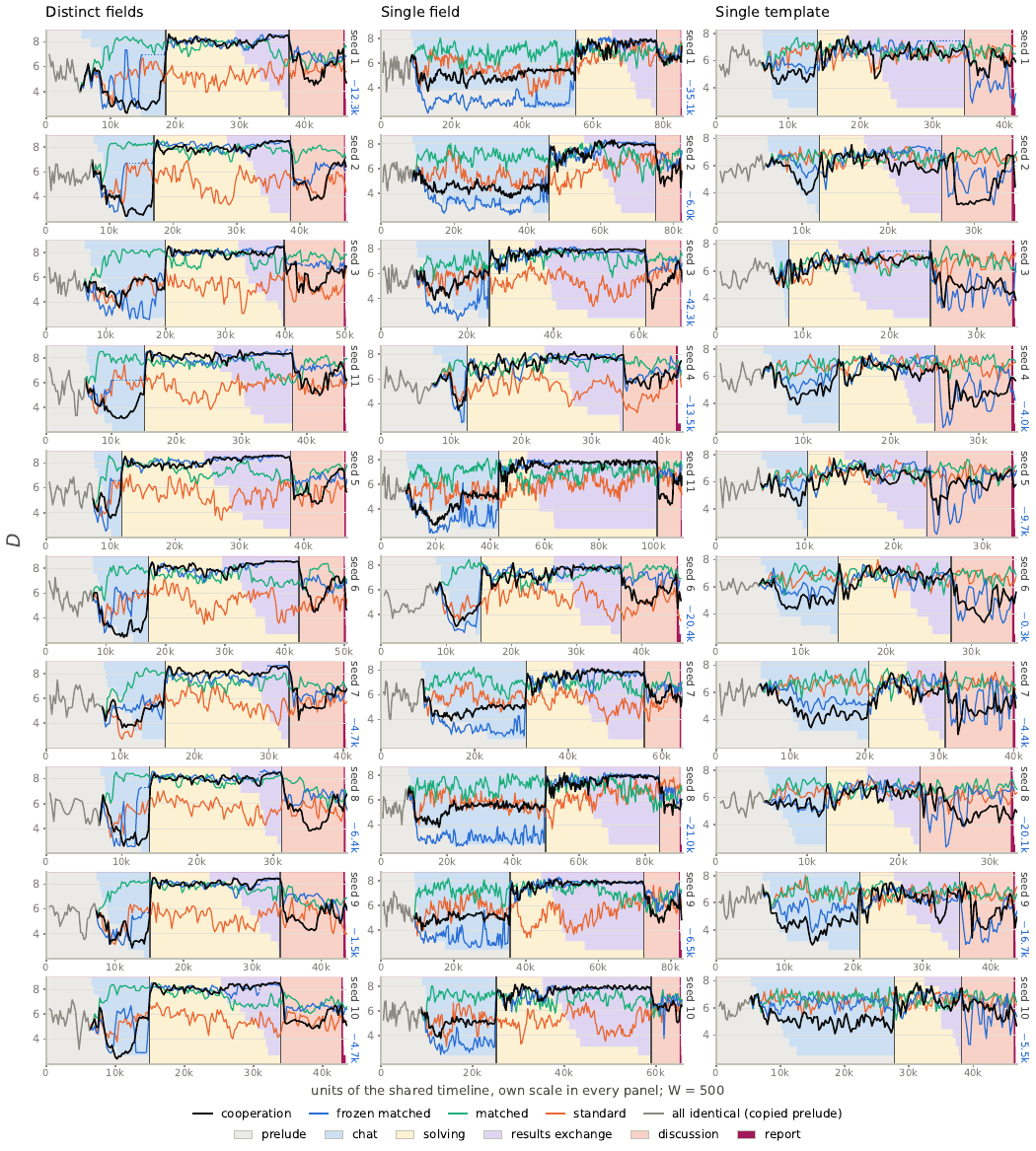}
\caption{The same as Fig.~\ref{fig:seeds-D} ($D$ in all ten seeds), but for $W = 500$.}
\label{fig:seeds-D-500}
\end{figure}

\begin{figure}[ht]
\centering
\includegraphics[width=\textwidth]{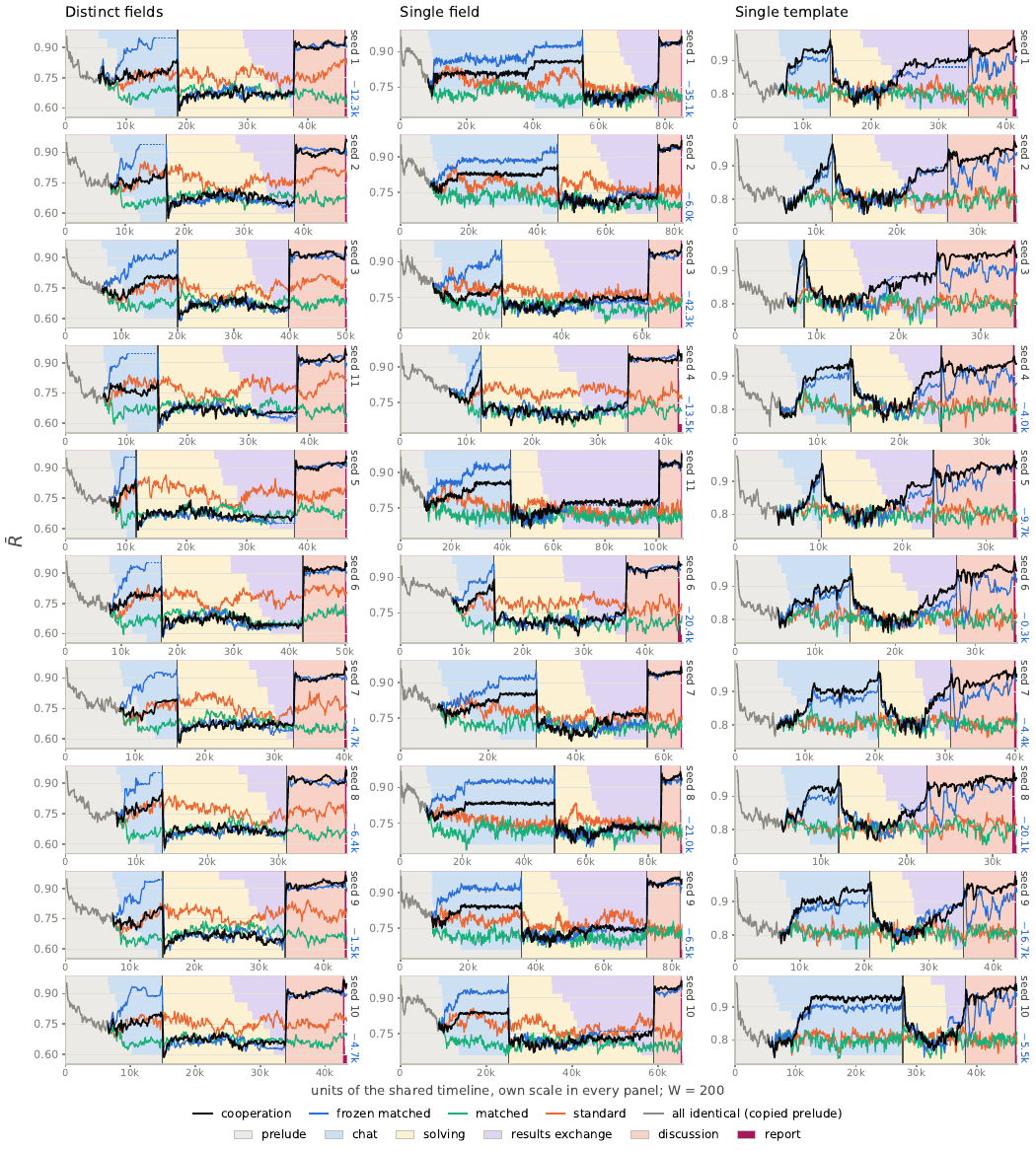}
\caption{The same as Fig.~\ref{fig:seeds-R} ($\bar R$ in all ten seeds), but for $W = 200$.}
\label{fig:seeds-R-200}
\end{figure}

\begin{figure}[ht]
\centering
\includegraphics[width=\textwidth]{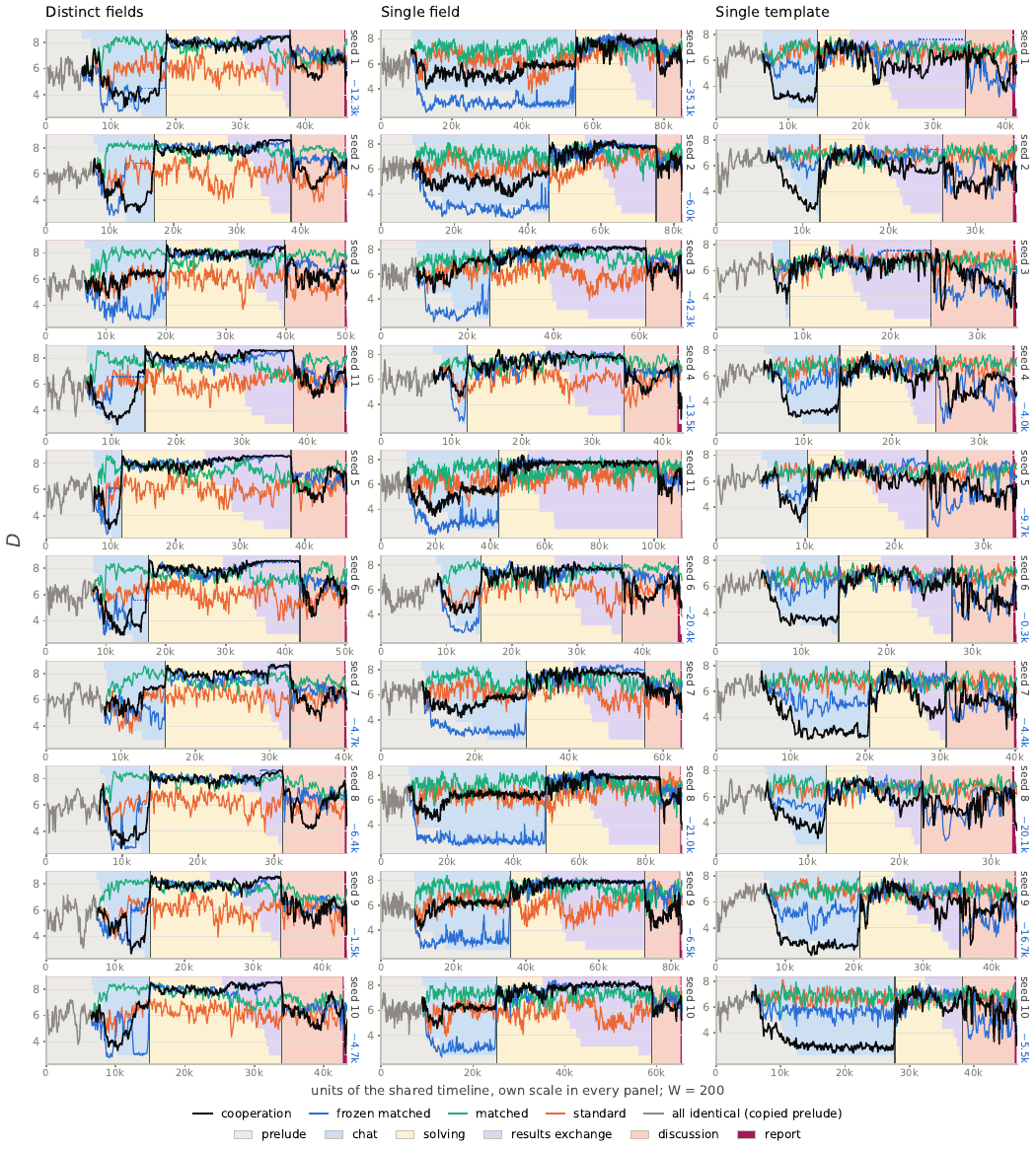}
\caption{The same as Fig.~\ref{fig:seeds-D} ($D$ in all ten seeds), but for $W = 200$.}
\label{fig:seeds-D-200}
\end{figure}

\begin{figure}[ht]
\centering
\includegraphics[width=\textwidth]{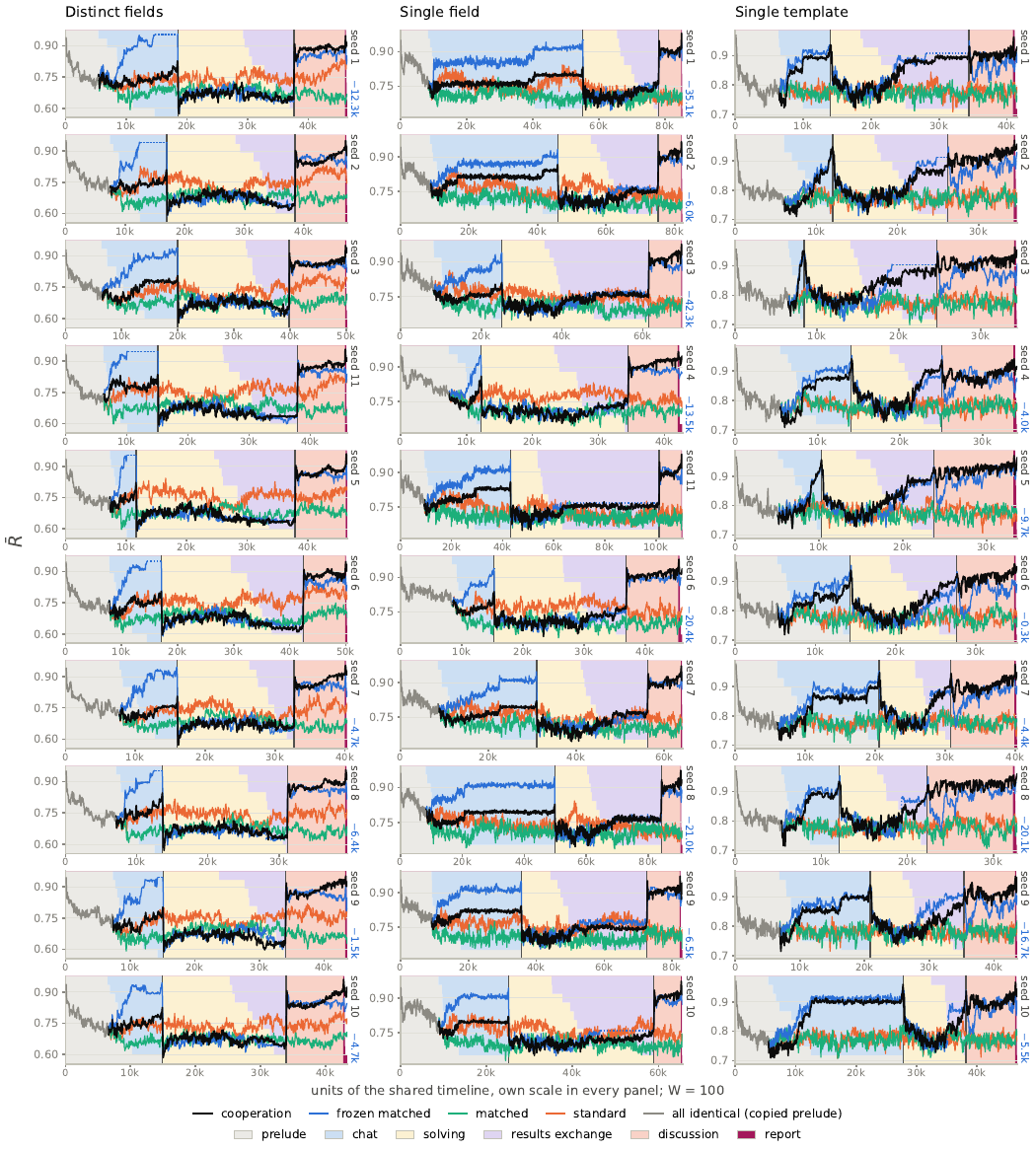}
\caption{The same as Fig.~\ref{fig:seeds-R} ($\bar R$ in all ten seeds), but for $W = 100$.}
\label{fig:seeds-R-100}
\end{figure}

\begin{figure}[ht]
\centering
\includegraphics[width=\textwidth]{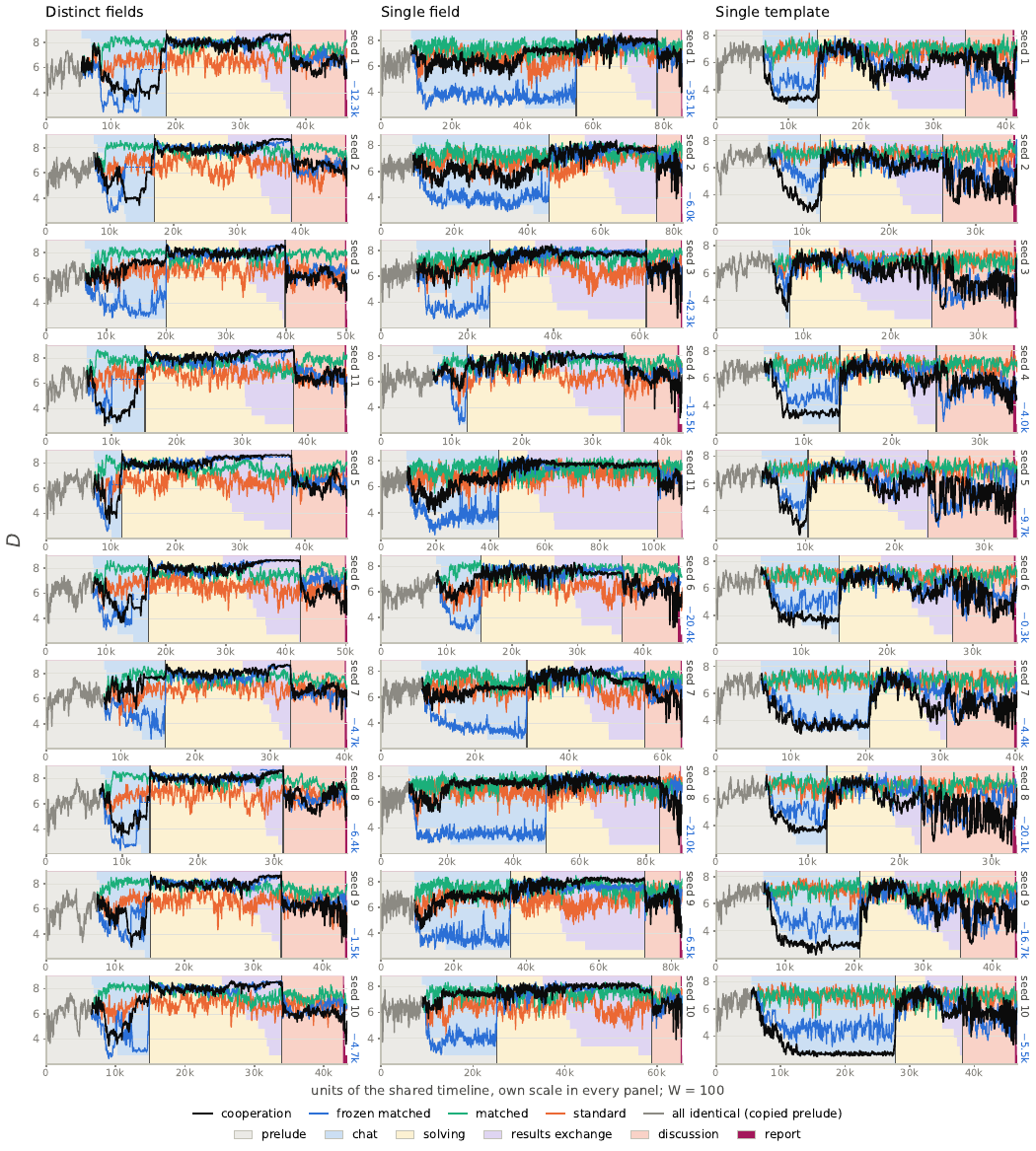}
\caption{The same as Fig.~\ref{fig:seeds-D} ($D$ in all ten seeds), but for $W = 100$.}
\label{fig:seeds-D-100}
\end{figure}

Figs.~\ref{fig:seeds-R-2000}--\ref{fig:seeds-D-100} show the cooperating population and its three baselines in all ten seeds at $W = 2000$, $500$, $200$ and $100$. The same for $W = 1000$ is shown in Figs.~\ref{fig:seeds-R} and~\ref{fig:seeds-D}.

\clearpage
\section{Share of correct solutions}
\label{app:accuracy}

For each problem set we graded the answers submitted in the ten runs used in the figures (Table~\ref{tab:accuracy}). We excluded the prelude. An answer was correct if every component matched the reference answer within the tolerance specified for that problem.

\begin{table}[h]
\begin{ruledtabular}
\begin{tabular}{lccc}
Population & Distinct fields & Single field & Single template \\
\hline
10 cooperating agents & 96/100 (96\%) & 98/100 (98\%) & 99/100 (99\%) \\
5 cooperating agents & 96/100 (96\%) & 96/100 (96\%) & 97/100 (97\%) \\
Standard & 973/1000 (97.3\%) & 937/1000 (93.7\%) & 981/1000 (98.1\%) \\
Matched & 965/1000 (96.5\%) & 922/1000 (92.2\%) & 983/1000 (98.3\%) \\
Frozen matched & 97/100 (97\%) & 93/100 (93\%) & 99/100 (99\%) \\
\end{tabular}
\end{ruledtabular}
\caption{Number and percentage of correct answers to the ten problems in each set. The cooperating agents divide the ten problems among themselves, one problem per agent in the group of ten and two per agent in the group of five. In the standard and matched populations each agent solves all ten problems. Frozen matched reuses each matched agent's first solution.}
\label{tab:accuracy}
\end{table}

The two mixed populations share the same five cooperating agents, whose answers we count once. The answers of the independent agents are already included in the standard and matched rows.

On single field, the problem of computing the leading principal minors accounted for 26 of the 63 errors in the standard population and 36 of the 78 in the matched population.

The four runs in which agents started solving during the distribution chat (Sec.~\ref{sec:implementation}) are excluded from Table~\ref{tab:accuracy}. In the two original ten-agent runs, 10 of 10 answers were correct on distinct fields (seed 4) and 9 of 10 on single field (seed 5). In both original five-agent runs on single field (seeds 8 and 11), all ten answers were correct.

\end{document}